\documentclass[sigconf,nonacm]{acmart}
\usepackage{tikz}
\usetikzlibrary{arrows.meta,positioning,fit}

\begin{document}

\title{DP-CondFL: Differentially Private Client-Conditional Federated Learning for Heterogeneous Data}\titlenote{This work was supported by Vinnova, Sweden's innovation agency, through project LEAKPRO II: Operational Privacy Risk Management for AI Systems (ref.\ 2025-03066).}

\author{Rickard Br\"annvall}
\authornote{Code: \url{https://anonymous.4open.science/r/DPCondFL_anonymous_code-EDBA/}}
\affiliation{\institution{RISE Research Institutes of Sweden}\country{Sweden}}
\email{rickard.brannvall@ri.se}

\begin{abstract}
In federated learning the data of the clients often follow different distributions, and a single
model can fit them poorly. The usual remedy is one model per cluster of similar clients, or one per
client. Each such model is trained on only part of the data, and forming the clusters requires
information about individual clients; both are costly under differential privacy, and the second
conflicts with secure aggregation. Client-conditional federated learning (CondFL) instead trains one
model for all clients and gives it statistics of each client's own data as an additional input. We
present DP-CondFL, which makes this approach differentially private at the level of the record. Each
client computes a fingerprint of its data distribution from first and second moments and releases it
once under a Gaussian mechanism (privacy budget $\varepsilon_s$), the model is trained with DP-SGD
(budget $\varepsilon_g$), and the two guarantees are composed. The fingerprint needs a budget of its own
although it never leaves the client. In a simulated federation on image data, at $\varepsilon_g \le 10$
and $\varepsilon_s = 10$, which compose to a total budget of about 16, DP-CondFL is 0.15 to 0.39 more
accurate than a single model without conditioning on five testbeds. As a reference for clustered methods
we use an oracle that trains one model per cluster and is assumed to recover the clusters without error
from the same released fingerprints. At this budget DP-CondFL is within about 0.01 of the oracle on four
testbeds with 2 to 20 clusters, and 0.09 more accurate on a testbed with 32 clusters. Accuracy is
measured with fingerprints computed from held-out data, because a conditioned model can use a
fingerprint merely to identify its clients: with random keys in place of fingerprints, a model can recover
most of the oracle's accuracy on the keys seen in training and little or none of it on new ones.
\end{abstract}


\maketitle

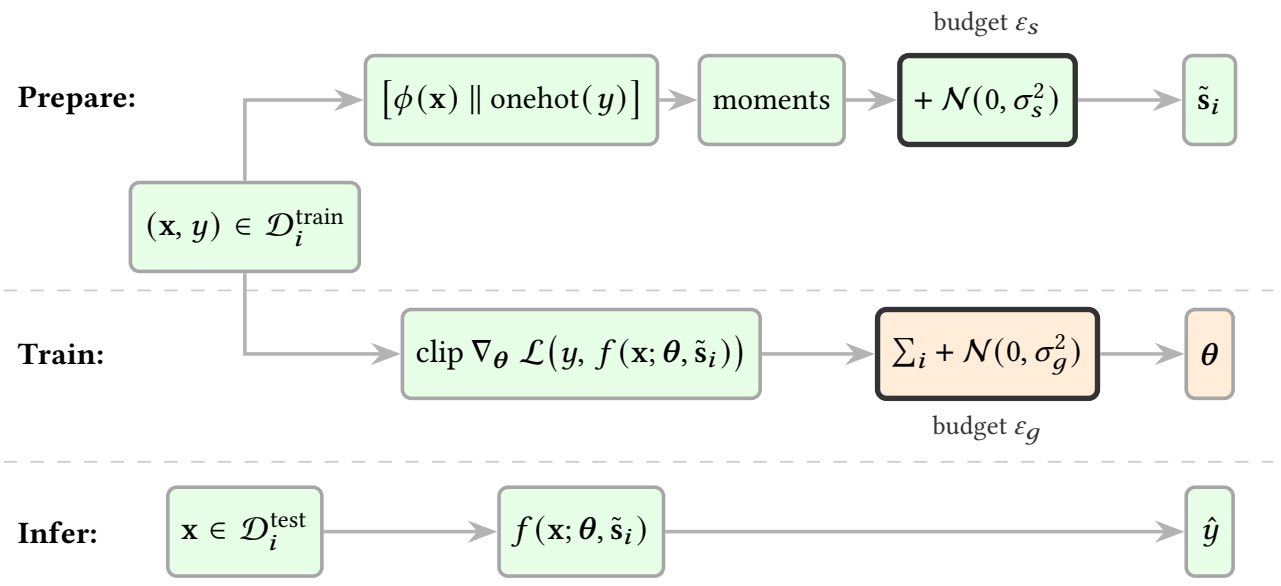
\begin{figure}
  \centering
  \resizebox{\columnwidth}{!}{\begin{tikzpicture}[
  >=Stealth,
  cbox/.style={draw=gray!70, thick, rounded corners=2pt, minimum height=7mm, font=\footnotesize, inner sep=3pt, fill=green!10},
  gbox/.style={draw=gray!70, thick, rounded corners=2pt, minimum height=7mm, font=\footnotesize, inner sep=3pt, fill=orange!15},
  dpstep/.style={draw=black!80, very thick},
  stagelbl/.style={font=\footnotesize\bfseries, anchor=west},
  budget/.style={font=\scriptsize, text=black!80},
  arr/.style={->, thick, gray!60},
  sep/.style={dashed, gray!40},
]
\def\ya{2.8}
\def\yd{1.8}
\def\yb{0.8}
\def\yc{-0.6}
\def\xr{9.0}
\def\xd{1.4}

\node[cbox] (data) at (\xd, \yd) {$(\mathbf{x}, y) \in \mathcal{D}_i^{\text{train}}$};

\node[stagelbl] at (-0.5, \ya) {Prepare:};
\node[cbox] (zi) at (3.5, \ya) {$\bigl[\phi(\mathbf{x}) \,\|\, \text{onehot}(y)\bigr]$};
\node[cbox] (mom) at (5.55, \ya) {moments};
\node[cbox, dpstep] (noise) at (7.25, \ya) {$+\,\mathcal{N}(0,\sigma_s^2)$};
\node[cbox] (si) at (\xr, \ya) {$\tilde{\mathbf{s}}_i$};
\node[budget] at (7.25, \ya+0.6) {budget $\varepsilon_s$};
\draw[arr] (data.north) |- (zi.west);
\draw[arr] (zi) -- (mom);
\draw[arr] (mom) -- (noise);
\draw[arr] (noise) -- (si);

\draw[sep] (-0.5, 1.3) -- (\xr+0.5, 1.3);
\node[stagelbl] at (-0.5, \yb) {Train:};
\node[cbox] (loss) at (4.05, \yb) {$\mathrm{clip}\,\nabla_{\boldsymbol{\theta}}\,\mathcal{L}\bigl(y,\, f(\mathbf{x};\boldsymbol{\theta},\tilde{\mathbf{s}}_i)\bigr)$};
\node[gbox, dpstep] (fl) at (7.25, \yb) {$\sum_i +\,\mathcal{N}(0,\sigma_g^2)$};
\node[gbox] (theta) at (\xr, \yb) {$\boldsymbol{\theta}$};
\node[budget] at (7.25, \yb-0.6) {budget $\varepsilon_g$};
\draw[arr] (data.south) |- (loss.west);
\draw[arr] (loss) -- (fl);
\draw[arr] (fl) -- (theta);

\draw[sep] (-0.5, -0.05) -- (\xr+0.5, -0.05);
\node[stagelbl] at (-0.5, \yc) {Infer:};
\node[cbox] (xtest) at (\xd, \yc) {$\mathbf{x} \in \mathcal{D}_i^{\text{test}}$};
\node[cbox] (finfer) at (4.05, \yc) {$f(\mathbf{x};\boldsymbol{\theta},\tilde{\mathbf{s}}_i)$};
\node[cbox] (yhat) at (\xr, \yc) {$\hat{y}$};
\draw[arr] (xtest) -- (finfer);
\draw[arr] (finfer) -- (yhat);
\end{tikzpicture}}
  \caption{DP-CondFL for client~$i$. Green boxes are client-local; orange boxes involve the
  federation; thick borders mark the two steps that spend privacy budget. \textbf{Prepare}: the
  client computes moments of its embedded, label-augmented data once and adds Gaussian noise
  (budget $\varepsilon_s$), giving the statistic $\tilde{\mathbf{s}}_i$. \textbf{Train}: clipped
  per-example gradients of the shared model, conditioned on $\tilde{\mathbf{s}}_i$, are summed over
  clients and noised once (budget $\varepsilon_g$). \textbf{Infer}: the client uses the shared
  model with its own $\tilde{\mathbf{s}}_i$. Adapted from the pipeline figure of
  CondFL~\cite{brannvall2026flics_arxiv}.}
  \label{fig:pipeline}
\end{figure}

\section{Introduction}\label{sec:introduction}
Federated learning lets a group of organisations train a model on their joint data without sharing the
data~\cite{kairouz2021advances}. Typical participants are hospitals, banks or schools, whose data are
records about individuals~\cite{liu2022privacysilo}. A model trained on such records can reveal them,
and differential privacy bounds how much it reveals about any one record. In its standard form, FedAvg~\cite{mcmahan2017fedavg}, all clients
train a single shared model. In practice the data of the clients differ: they hold
different classes, see different inputs, or label the same inputs differently. A single model then fits
none of them well, and the usual remedy is to personalise, by grouping clients with similar data and
training one model per group, or by training one model per
client~\cite{tan2022pflsurvey,ghosh2020ifca,sattler2020cfl}.

Under differential privacy this remedy is costly, for two reasons. First, every model is trained on only
a part of the data, and each is trained with noise of its own. At a given privacy budget, the accuracy
that a model loses to the noise is larger the fewer records it is trained on, so dividing the data among
several models costs more under privacy than without it. Second,
forming the groups requires comparing individual clients. In a private federation the updates are
combined by secure aggregation, a protocol under which the server sees only the sum of the clients'
updates, and information about individual clients is what such a protocol hides. Releasing it would have
to be paid for from the privacy budget.

Client-conditional federated learning (CondFL)~\cite{brannvall2026flics_arxiv}
avoids both. It keeps one model for all clients and gives the model, as an additional input, a
description of the client's data distribution that the client computes from its own data. All clients
contribute to the training of the same model, so no model is trained on only a part of the federation's
data; the clients send the same updates as in FedAvg, and no step groups them. CondFL was proposed and
evaluated without privacy.

This paper makes CondFL differentially private. The description of the client's data, which we call the
client's \emph{distributional fingerprint}, is computed from private records and has to be protected
itself. In DP-CondFL (Figure~\ref{fig:pipeline}) each client releases its fingerprint once under a Gaussian mechanism with a budget
$\varepsilon_s$, the model is trained with DP-SGD with a budget $\varepsilon_g$, and the guarantee at
the level of the record composes the two. The fingerprint never has to leave the client. The noise on it
can nevertheless not be omitted: the fingerprint enters the gradient of every record of the client, and
without noise a single record would influence the model through all of them, which the analysis of
DP-SGD does not allow. The method is intended for federations of organisations whose data are
heterogeneous and consist of records about individuals: every record receives a guarantee, and the
organisations do not have to disclose which of them hold similar data. Our implementation also differs from CondFL in two other respects. CondFL
conditions on the eigenvalues of a principal component analysis of the client's data; we examine a wider
set of statistics, adding the first and second moments. And we add an evaluation on held-out data.

A conditioned model can reach a high accuracy in two ways. It can use what the fingerprint says about
the client's data. It can also use the fingerprint only to recognise the client, and memorise the
labelling of each client, because every record of a client carries the same fingerprint. The accuracy
measured with the fingerprints the model was trained on is the same in both cases. We distinguish them
by evaluating every trained model a second time, with a fingerprint computed from held-out data of the
same distribution, and by a control in which the fingerprint is replaced by a random key.

Our experiments simulate the federation on a single machine. They measure accuracy and privacy budgets,
which do not depend on how the sum of the gradients is computed, and we have not implemented a secure
aggregation protocol. We compare DP-CondFL with three references. \emph{FedAvg} is the single shared
model without conditioning. \emph{Local} trains a separate model for each client on that client's data
alone. \emph{Oracle} is told the clusters and trains one model for each. Oracle represents a clustered
method that finds the clusters from the released fingerprints without error, and so bounds what such
methods can reach. It is charged the privacy budget of that release; we do not run a particular clustered method.

The contributions of the paper are:
\begin{itemize}
  \item A differentially private release of a fingerprint built from the first and second moments of a
        client's data, composed with DP-SGD into an end-to-end guarantee at the level of the record.
        The analysis shows why the fingerprint needs a budget of its own although it stays on the
        client.
  \item An evaluation protocol, consisting of the held-out fingerprint and the random-key control,
        which shows whether a model uses the distributional information in the fingerprint or only
        identifies its clients. The fingerprint built from the second moment passes it on all 49
        testbeds examined; a random key does not.
  \item The trade-off between privacy and accuracy on five testbeds (Table~\ref{tab:headline}). Under
        DP-SGD, DP-CondFL is more accurate than FedAvg on all of them from $\varepsilon_g = 1$. At
        equal total budget it is comparable with Oracle from moderate budgets on the four testbeds
        with 2 to 20 clusters, and more accurate at every budget on the testbed with 32.
  \item The cost of the release. At $\varepsilon_s = 10$ it changes the accuracy by less than 0.01
        when training is not private, and conditioning adds as little as 1\% to the parameters of the
        model.
        Membership-inference attacks, run as a consistency check, find the same leakage with and
        without the noise on the fingerprint.
\end{itemize}

\begin{table*}
  \centering
  \begin{tabular}{l cccc cccc}
\toprule
 & \multicolumn{4}{c}{without DP-SGD ($\varepsilon_g = \infty$)} & \multicolumn{4}{c}{DP-SGD, $\varepsilon_g \le 10$} \\
\cmidrule(lr){2-5}\cmidrule(lr){6-9}
 & & & \multicolumn{2}{c}{CondFL} & & & \multicolumn{2}{c}{CondFL} \\
testbed & FedAvg & Oracle & $\varepsilon_s{=}\infty$ & $\varepsilon_s{=}10$ & FedAvg & Oracle & $\varepsilon_s{=}\infty$ & $\varepsilon_s{=}10$ \\
\midrule
E1 CIFAR-100 & 0.452 & 0.679 & 0.680 & 0.682 & 0.320 & 0.582 & 0.596 & 0.593 \\
E3a MNIST & 0.794 & 0.993 & 0.993 & 0.994 & 0.792 & 0.983 & 0.984 & 0.981 \\
E3b Fashion-MNIST & 0.515 & 0.908 & 0.905 & 0.912 & 0.495 & 0.875 & 0.876 & 0.871 \\
E4b CIFAR-10 & 0.660 & 0.877 & 0.880 & 0.882 & 0.656 & 0.814 & 0.813 & 0.808 \\
E5c CelebA & 0.498 & 0.867 & 0.911 & 0.911 & 0.500 & 0.795 & 0.886 & 0.886 \\
\bottomrule
\end{tabular}

  \caption{Test accuracy on the five main testbeds, trained without DP-SGD and under DP-SGD
  at a gradient budget $\varepsilon_g \le 10$. FedAvg trains one model on all clients and ignores
  their differences; Oracle is told which clients share a distribution and trains one model per
  such cluster; CondFL trains one model on all clients, conditioned on each client's fingerprint,
  and is never told the clusters. (Local, in the figures, trains one model per client.)
  CondFL is read on a held-out realisation of the
  client's statistic, with the statistic either clean ($\varepsilon_s = \infty$) or released at
  $\varepsilon_s = 10$. With the release, the composed budget at $\varepsilon_g \le 10$ is
  $\varepsilon_s \oplus \varepsilon_g \approx 16$, and Oracle is charged the same $\varepsilon_s$
  (Section~\ref{sec:setup}). Each cell is the configuration and epoch with
  the best validation accuracy among those with at least three seeds, reported on test.
  }
  \label{tab:headline}
\end{table*}

\section{Background}\label{sec:background}
In FedAvg~\cite{mcmahan2017fedavg} the clients compute updates of a shared model on their own data in
every round, and a server averages the updates. A single model can fit clients poorly when their data
follow different distributions~\cite{zhao2018noniid,kairouz2021advances}. Personalised federated
learning~\cite{tan2022pflsurvey} gives different clients different models. Clustered methods group
clients with similar data and train one model per group~\cite{ghosh2020ifca,sattler2020cfl}. Other
methods train one model per client and tie it to a shared model or to the models of other
clients~\cite{smith2017fedmtl,fallah2020perfedavg,li2021ditto,marfoq2021fedem}.

\paragraph{CondFL}
CondFL~\cite{brannvall2026flics_arxiv} keeps a single model and gives it, as an
additional input, a vector of statistics of the client's own data. Clients with similar data have similar
statistics and are treated alike by the model. The statistics in that work are the leading eigenvalues
of a principal component analysis of the client's embedded inputs together with their labels, computed
without any privacy mechanism, and a model is evaluated with the statistics of the data it was trained
on. The work also defines a catalogue of testbeds ordered by the kind of heterogeneity between clients.
We use this catalogue in our experiments and refer to it as the FLICS testbeds.

\paragraph{Differential privacy.}
A randomised mechanism $\mathcal{M}$ is $(\varepsilon, \delta)$-\hspace{0pt}differentially
private~\cite{dwork2014algorithmic} if for every pair of adjacent data sets $D$ and $D'$ and every set
$S$ of outputs
\[
  \Pr[\mathcal{M}(D) \in S] \le e^{\varepsilon} \Pr[\mathcal{M}(D') \in S] + \delta .
\]
The parameter $\varepsilon$ bounds how much the probability of any output can change when the data
change to an adjacent data set, so a smaller $\varepsilon$ is a stronger guarantee; we call it the
privacy budget of the mechanism. The parameter $\delta$ is a small probability with which this bound may
fail, and is chosen below the reciprocal of the number of records. We use add/remove adjacency at the level of the record: $D$ and $D'$ are adjacent if one is obtained from
the other by adding or removing a single record. The alternative in federated learning is the level of
the client, where adjacent data sets differ in all records of one client~\cite{mcmahan2018userdp}. We
use three standard properties. The \emph{Gaussian mechanism} releases a function of the data with
Gaussian noise added; its guarantee is determined by the ratio of the noise to the sensitivity of the
function, the largest change in Euclidean norm between adjacent data sets. For a matrix of second
moments this mechanism was analysed for private principal component
analysis~\cite{dwork2014analyzegauss}. By \emph{post-processing}, anything computed from the output of
a differentially private mechanism without further access to the data has the same guarantee. By
\emph{composition}, several mechanisms applied to the same data are together differentially private
with a budget that accumulates, also when a later mechanism depends on the output of an earlier one;
mechanisms applied to disjoint parts of the data compose in parallel, and the budget is the largest of
theirs. We compute composed budgets with R\'enyi differential privacy~\cite{mironov2017renyi}, in which
the divergences of the mechanisms add at every order and the total is converted to
$(\varepsilon, \delta)$ once.

DP-SGD~\cite{abadi2016dpsgd} trains a model under differential privacy. In every step a batch is
sampled, each record being included independently with a fixed probability, the sampling rate. The
gradient of each record in the batch is computed and clipped to a fixed norm, the clipped gradients are
summed, and Gaussian noise with a standard deviation of the noise multiplier times the clipping norm is
added before the model is updated. Since one record changes the sum by at most the clipping norm, every
step is a Gaussian mechanism, and the budget of a training run follows by composition from the sampling
rate, the noise multiplier and the number of steps. For a given budget, the accuracy lost to the noise
is larger the fewer records the model is trained on; for convex problems the error caused by privacy is
known to fall with the product of the budget and the number of records~\cite{bassily2014private}, and for
deep networks private learning has been found to need much more data, or features learned on public data
from a similar domain~\cite{tramer2021better}. In federated learning the sum runs
over the records of all clients. Secure aggregation protocols let the server learn this sum and nothing about the
contributions of individual clients~\cite{bonawitz2017secagg,kairouz2021advances}, so that the noise has to be added only
once, to the sum. A method that inspects the updates or the models of individual clients in order to
group them cannot be run under such a protocol without revealing more than the sum.

Differential privacy limits what an attacker can infer about any single record. A
\emph{membership-inference attack} tries to decide whether a given record was in the training data of a
model, and under $(\varepsilon, \delta)$-differential privacy its true-positive rate is at most
$e^{\varepsilon}$ times its false-positive rate plus $\delta$. Running such attacks therefore measures
what a trained model leaks in practice, which can be far less than the bound allows, and their success is
reported as the true-positive rate at a low false-positive rate. LiRA~\cite{carlini2022membership}
compares the output of the attacked model on a record with the outputs of shadow models trained with and
without that record; RMIA~\cite{zarifzadeh2024lowcost} and BASE~\cite{lassila2025base} are later attacks
of the same kind that need fewer shadow models.

\section{Method}\label{sec:method}
We consider a cross-silo federation: a moderate number of clients, each holding many records, all of
which take part in every round of training. The clients fall into clusters with different data
distributions, and neither the server nor the clients know which client belongs to which cluster. The
unit of privacy is the record. Everything that leaves a client is protected by $(\varepsilon,
\delta)$-differential privacy at the level of a single record, under add/remove adjacency. The adversary
sees the trained model and the noised sum of gradients of every round. The fingerprints stay on the
clients; the guarantee nevertheless holds for an adversary who sees them as well, since the analysis
treats them as released. We do not
claim a guarantee at the level of the client. In the cross-silo setting a client is an organisation
whose participation is known, and what needs protection is the individuals whose records it
holds~\cite{liu2022privacysilo}.

\paragraph{Overview.}
DP-CondFL trains one model for all clients. The model takes the input $x$ and a vector that describes
the data distribution of client $i$, the client's \emph{distributional fingerprint}.
Figure~\ref{fig:pipeline} shows the three steps. In the first, each client computes its fingerprint
$\mathbf{s}_i$ from its own training data, once, and adds Gaussian noise to it, which gives
$\tilde{\mathbf{s}}_i$; this spends the budget $\varepsilon_s$. In the second, the model is trained across the clients with DP-SGD, which spends the
budget $\varepsilon_g$; each client computes its gradients of the model
$f_\theta(x, \tilde{\mathbf{s}}_i)$ with its own fingerprint as the conditioning input. In the third, a
client uses the shared model with its own fingerprint. Because there is a single
model, what the clients send during training is what they send in FedAvg, and no step groups the
clients. The fingerprint is needed only by the client it belongs to, so it can stay on the client.

\paragraph{The distributional fingerprint.}
A fixed embedding $\phi$ maps every input to a vector of width 16. It is trained on public data that is
disjoint from the clients' data, and it is not updated. A record $(x, y)$ gives the row
$z = [\phi(x); \psi(y)]$, where $\psi(y)$ is a standardised encoding of the label. Including the label
lets the fingerprint describe how a client labels its inputs and not only what its inputs are. Rows are
clipped to a fixed norm $C$, which bounds the influence of a single record
(Section~\ref{sec:privacy}). The federation fixes a nominal number of rows per client, $n$, which is
public. From its rows a client computes the first moment and the centred second moment,
\[
  \mu_i = \frac{1}{n} \sum_{j} z_j, \qquad
  M_i = \frac{1}{n} \sum_{j} z_j z_j^{\top} - \mu_i \mu_i^{\top} .
\]
The second moment is \emph{truncated to its $k$ leading components}: $M_i$ is replaced by
$V_i V_i^{\top}$, where the $k$ columns of $V_i$ are the leading eigenvectors of $M_i$ scaled by the
square roots of their eigenvalues. The number of components is small, between 2 and 8 in our experiments
(Section~\ref{sec:setup}). The noise of the first step is added before the truncation (Section~\ref{sec:privacy}).
The truncation therefore spends no budget. In the rest of the paper ``second moment''
means this truncated second moment.

The fingerprint $\mathbf{s}_i$ is the first moment, the second moment or both, and we name the three variants in
this way. For comparison we also use the eigenvalues of $M_i$ as a statistic, with the $l$-th largest
eigenvalue multiplied by $l$ to bring them to a common scale; we call this variant the eigenvalues. We
use the word statistic for any of these vectors. A fingerprint describes the client's data, and because
it is specific to the client it can also serve to identify the client.
Section~\ref{sec:fingerprint-or-identifier} examines which of the two a trained model relies on.

\paragraph{Conditioning.}
The fingerprint enters the model at the first fully connected layer. With $u$ the ordinary input of
that layer, its pre-activation becomes
\[
  a = W u + W_s\, \tilde{\mathbf{s}}_i + b ,
\]
and the rest of the model is unchanged: without the term $W_s\, \tilde{\mathbf{s}}_i$ it is the model that the methods
without conditioning train. The map $W_s$ takes one of two forms. It is either a \emph{full matrix},
trained without a constraint on its rank, or a \emph{low-rank map} $W_s = Q P$ of rank $r$, in which one
of the factors $Q$ and $P$ is trained and the other is fixed. The fixed factor is drawn at random,
independently of the data, and the trained factor starts at zero, so that the model starts as the model
without conditioning. We write low-rank $P$
or low-rank $Q$ for the factor that is trained. The two forms differ in how they scale. The second
moment has $q = d(d+1)/2$ distinct entries for rows of dimension $d$. For a layer of width $h$ the full
matrix has $h q$ parameters, which grows with the square of $d$. The low-rank map has $r q$ trained
parameters when $P$ is trained, and $h r$ when $Q$ is trained, which does not depend on $d$. The rank
$r$ of the map is unrelated to the number of components $k$ of the second moment: $k$ sets how much of
the noised second moment is kept, and $r$ sets how many parameters the conditioning adds.

\paragraph{Training.}
In each round every client computes per-example gradients of the shared model on a batch of its records
and clips them. The clipped gradients of all clients
are summed, and Gaussian noise is added to the sum before the model is updated, as in DP-SGD. We assume
that the sum is computed by a secure aggregation protocol, so that no party sees the contribution of an
individual client, and that the protocol has good numerical precision, as can be obtained for example
with a protocol based on CKKS homomorphic encryption~\cite{cheon2017ckks}. The noise can then be added
in any way that gives a single Gaussian draw on the sum, for example by every party contributing a
share. In our experiments the federation is simulated and no such protocol is run
(Section~\ref{sec:setup}). Because DP-CondFL trains a single model, one noise draw per round serves all
clients, whereas a method that trains one model per cluster or per client adds noise to each of its
models. Although the fingerprint stays on the client, its protection has to be considered. The fingerprint
enters the gradient of every record of the client, so that without noise on the fingerprint a single
record would influence the model through all of them. Section~\ref{sec:privacy} analyses this.

\section{Privacy analysis}\label{sec:privacy}
DP-CondFL uses every record twice: once in the fingerprint of its client and once in the gradients of
training. Both uses are protected at the level of the record under add/remove adjacency, and the
guarantee of the method is the composition of the two. Appendix~\ref{app:mechanism} states the release
and the composition as propositions, with proofs.

\paragraph{Need for the noise.}
The analysis of DP-SGD~\cite{abadi2016dpsgd} bounds the influence of one record on the sum of gradients
of a round by the clipping norm. This presupposes that a record affects only its own gradient. With a
fingerprint computed without noise the assumption fails. Removing one record changes the fingerprint,
and with it the gradient of every other record of the same client, so that the sum can change by the
clipping norm times the number of that client's records in the batch. Releasing the fingerprint under
differential privacy first restores the bound. Training is then analysed conditionally on the released
fingerprints, which are fixed inputs, so that a record again influences only its own clipped gradient,
and the two mechanisms compose adaptively. The same holds for any quantity that is computed from a
client's data and shared by its records: it cannot enter training without a budget of its own. With
the clean statistic, which we include in the experiments as a reference, CondFL therefore has no formal
guarantee.

\paragraph{Release of the fingerprint.}
A client computes two sums over its clipped rows, $A_i = \sum_j z_j$ and
$B_i = \sum_j z_j z_j^{\top}$. Since every row has norm at most $C$, adding or removing one record
changes $A_i$ by at most $C$ in Euclidean norm and $B_i$ by at most $C^2$ in Frobenius norm. The client
adds Gaussian noise to each sum in proportion to these sensitivities. The moments $\mu_i$ and $M_i$ of
Section~\ref{sec:method} are then computed from the noised sums, and so are the truncation, the
conditioning and everything else that uses the fingerprint; all of this is post-processing and spends no
further budget. Two quantities in this construction are fixed without looking at the clients' data. The
clipping norm $C$ is set in advance from the width of the embedding and the size of the label encoding,
because a bound estimated from the data would itself have to be paid for. The divisor $n$ is the nominal
number of rows per client, which is public and does not depend on the client's data. The two noise scales are chosen so that the release of
both sums together satisfies $(\varepsilon_s, \delta)$-differential privacy, using the exact
privacy curve of the Gaussian mechanism. When both sums are released, a share $\rho = 0.1$ of the budget
is spent on $A_i$ and the rest on $B_i$. A fingerprint that consists of the first moment alone releases
only $A_i$ and spends the whole budget on it.

\paragraph{Composition.}
Training uses DP-SGD with Poisson sampling of the records. The gradient budget $\varepsilon_g$ is
computed with R\'enyi differential privacy~\cite{mironov2017renyi} from the sampling rate, the noise
multiplier and the number of steps of the run. For the end-to-end guarantee, the R\'enyi divergences of
the fingerprint release and of training are added at every order and converted once to
$(\varepsilon, \delta)$; we write the result as $\varepsilon_s \oplus \varepsilon_g$. It is smaller than
the sum of the two budgets: $\varepsilon_s = 10$ and $\varepsilon_g = 10$ compose to about 16. We use
$\delta = 10^{-5}$, and $\delta = 10^{-6}$ for models trained on more than $10^5$ records, so that
$\delta$ is below the reciprocal of the number of records for every model.

\paragraph{Scope.}
The analysis assumes that only the noised sum of gradients leaves the secure aggregation
(Section~\ref{sec:method}). A protocol with finite precision realises a discretised version of the
Gaussian mechanism, which has to be accounted for accordingly~\cite{kairouz2021distributed}; we do not
analyse a particular protocol.
The guarantee is at the level of the record. It does not cover properties of a client as a whole, such
as its data distribution, which the fingerprint describes by design.

\section{Experimental set-up}\label{sec:setup}
In every testbed the clients are divided into clusters. The clients of a cluster share a data
distribution, and the distributions of different clusters differ.

\paragraph{Methods.}
We compare four training methods. \emph{FedAvg} trains one model on all clients, without conditioning.
It is the standard set-up of federated learning and takes no account of the differences between
clusters. \emph{Local} trains a separate model for each client, on that client's data alone, and is
included as a reference for comparison. \emph{Oracle} is told which cluster each client belongs to and
trains one model per cluster, on the data of the clients in it. It is a reference too, and not a method
that can be deployed: it represents a clustered method that finds the clusters without error, and so
marks what methods that identify clusters and train a model for each can at best reach. For the privacy
accounting we take this method to find the clusters from the released fingerprints of the clients, and
assume that it does so without error whatever the noise on them. Oracle is therefore charged the budget
$\varepsilon_s$ of the release as well.
\emph{CondFL} trains one model on all clients, conditioned on each client's statistic
(Section~\ref{sec:method}). We write CondFL for this model in all results and state whether its statistic
is clean or released; DP-CondFL is CondFL with the released statistic, trained under DP-SGD. FedAvg, Local and CondFL are never told which cluster a client belongs to.

\paragraph{Testbeds.}
Table~\ref{tab:testbeds} lists the five main testbeds. Four of them are taken from the
FLICS catalogue~\cite{brannvall2026flics_arxiv}, which orders testbeds by what differs between the clusters.
In E1 the clusters hold different classes (label shift): each of the 20 clusters holds 5 of the 100 classes of
CIFAR-100~\cite{krizhevsky2009cifar}. In E3a the clusters label the same inputs by different concepts (concept shift): one cluster labels an MNIST~\cite{lecun2010mnist}
digit by its parity (odd or even) and the other by its magnitude (large or small). In E3b the two
clusters use different permutations of the ten class labels of Fashion-MNIST~\cite{xiao2017fmnist}. E4b combines the first two
on CIFAR-10~\cite{krizhevsky2009cifar}: the clusters differ in how the classes are grouped into three labels and in which classes
they hold. Each of the four is one member of a family of testbeds that varies the data set, the number
of clusters and the number of clients per cluster, and is referred to by the name of its family. The catalogue has three further families, in which the
clusters differ in their inputs (covariate shift; E2a, E2b) or in the data set their data come from
(E4a). The four main testbeds are one from each of the four families in which Oracle is clearly ahead of
FedAvg, each on a different data set. They were chosen among twelve FLICS testbeds that we ran under
DP-SGD; the other eight are reported in Appendix~\ref{app:further-flics}.

The testbeds are used in two ways. The experiments with a privacy budget
(Sections~\ref{sec:release-cost}, \ref{sec:dpsgd} and~\ref{sec:mia}) are run on the main testbeds only.
The comparisons of statistics without DP (Sections~\ref{sec:fingerprint-or-identifier}
and~\ref{sec:statistics}) are run across the FLICS families, on every testbed where personalisation has
something to gain: we require that Oracle is at least 0.02 more accurate than FedAvg without DP. The
comparisons use 49 testbeds that meet this requirement (Appendix~\ref{app:testbeds}). In the families
E2a, E2b and E4a FedAvg is almost as accurate as Oracle, by 0.045 at most. Three testbeds of E2a and none
of E2b or E4a are among the 49, and for the same reason none of the main testbeds is taken from these
families.

The fifth testbed, E5c, is built on CelebA~\cite{liu2015celeba} so that the number of clusters can be varied. The task is to
predict $L$ binary labels for an image of a face, and accuracy is the share of labels predicted
correctly. Each label has a fixed pair of CelebA attributes, for the first label \emph{Male} and
\emph{Smiling}, and a cluster reads the label from one attribute of the pair. In addition, a cluster
either negates all of its labels or none of them. This gives $2 \cdot 2^{L}$ clusters, from 4 at $L = 1$
to 256 at $L = 7$. The data are dealt to 256 clients uniformly at random, about 500 training images to
each, so that all clients have the same distribution of images and differ only in how the images are
labelled. Because half of the clusters negate their labels, a model without conditioning is correct on
half of the labels whatever it predicts, and FedAvg is at an accuracy of 0.5, which is chance for binary
labels, by construction. A larger $L$ changes two things at once. Each client has more labels to
predict: the task at $L$ consists of the labels of the task at $L - 1$ and one more. The 256 clients are
also divided among more clusters, from 64 clients per cluster at $L = 1$ to a single client per cluster
at $L = 7$. Section~\ref{sec:many-clusters} reports results for every $L$ from 1 to 7. Everywhere else
we use $L = 4$, which has 32 clusters of 8 clients. It is in the middle of the range, and the cost of
training grows with $L$. Appendix~\ref{app:e5ab} gives the details of the
construction and results for two variants of it, one with the choice of attribute alone (E5a) and one in
which every label is in addition negated or not, separately for each label (E5b).

\paragraph{Readings of CondFL}
A trained CondFL model is evaluated with two versions of each client's statistic. The \emph{own}
reading uses the statistic the model was trained with, which is computed from the client's training
rows. The \emph{held-out} reading uses a statistic computed from rows that follow the client's
distribution and that the model has not seen, taken from the validation rows of other clients. Section~\ref{sec:fingerprint-or-identifier} shows why the two readings can differ. We report
the held-out reading unless stated otherwise.

\paragraph{Models.}
All models are convolutional networks trained from scratch. For the $28 \times 28$ grey-scale images of
MNIST and Fashion-MNIST the model has two convolutional layers and a fully connected layer of width 128.
For the $32 \times 32$ colour images of CIFAR-10 and CIFAR-100 it has four convolutional layers with
group normalisation and a fully connected layer of width 256. For CelebA it is a residual network with
group normalisation on $128 \times 128$ images. Without conditioning the models have 0.4 million
parameters on E3a and E3b, 1.1 million on E1 and E4b, and 0.7 million on E5c, and conditioning adds
between 0.8\% and 5.8\%. All methods train the same model, with or without the map from the
fingerprint, by SGD with momentum 0.9 and a constant learning rate. The public embedding $\phi$ is a
separate convolutional encoder (Appendix~\ref{app:testbeds}).

\paragraph{Statistic and map.}
Table~\ref{tab:testbeds} lists the statistic and the form of the map used on each main testbed. E5c
uses both moments with the low-rank map. The four FLICS testbeds use different combinations, all of
which Section~\ref{sec:statistics} compares. Without DP, their accuracy on these four testbeds differs
from that of both moments with the low-rank map by at most 0.011. The second moment keeps $k = 3$
components on the FLICS testbeds and $k = L + 1$ on E5c, and the low-rank map has rank $r = 10$. We
varied these settings in separate experiments without DP-SGD (Appendix~\ref{app:ablations}). The number
of components makes no difference on E5c: no $k$ from 2 to 7 changes the accuracy by more than 0.002. The rank
of the map matters only when it is very small, again on E5c: $r = 5$, 20 and 40 are within 0.001 of $r = 10$, and
$r = 2$ is worse by up to 0.014. A public embedding of width 64 instead of 16 changes the accuracy by
less than 0.01, in one direction on E4b and in the other on E3b.

\paragraph{Training and selection.}
The data of each client are split into training rows (80\%), from which the gradients and the training
statistic are computed, and validation rows (20\%). Test rows are taken from the test split of the data
set. All methods train on the same training rows. The federation is simulated: the training protocol of
Section~\ref{sec:method} is run on one machine, with one optimisation step per round and without the
secure aggregation.

Budgets are computed as described in Section~\ref{sec:privacy}. FedAvg is a single run of DP-SGD and
has the gradient budget $\varepsilon_g$ of that run. Oracle and Local train several models, one per
cluster or per client, each with its own run of DP-SGD on records that no other model sees; by parallel
composition their budget is the largest $\varepsilon_g$ among their models. FedAvg and Local spend no
budget $\varepsilon_s$. Oracle is charged the $\varepsilon_s$ of the fingerprints from which its clusters
are assumed to be found, and its total budget is composed in the same way as that of CondFL. The smaller $\delta = 10^{-6}$ applies to FedAvg and CondFL on E5c, which train
on 130\,258 records.

For each method and testbed we train a grid of configurations, which vary the learning rate and, under
DP-SGD, the batch size and the noise multiplier (Appendix~\ref{app:testbeds}), with at least three seeds
per configuration. Accuracy is averaged over seeds. We select the configuration and the epoch with the
highest validation accuracy and report the test accuracy there; for CondFL both are on the held-out
reading. Under DP-SGD this selection is made separately for each budget, among the configurations and
epochs whose $\varepsilon_g$ is within the budget. For Oracle and Local, which train several models, the
accuracy is the average over their models weighted by the number of rows, and one configuration is
selected for all models together. Choosing the configuration and the epoch on the clients' validation
data is itself a use of private data. We do not account for its privacy cost for any of the methods: the objective of this
study is to compare different training settings, not to release a model.

\begin{table*}
  \centering
  \small
  \begin{tabular}{lll rrr l}
\toprule
 & data & what differs between clusters & clusters & clients & rows/client & statistic (map) \\
\midrule
E1  & CIFAR-100 & classes: each cluster holds 5 of the 100 classes & 20 & 100 & 400 & first moment (full) \\
E3a & MNIST & labelling: digits labelled by parity or by magnitude & 2 & 200 & 237 & both moments (full) \\
E3b & Fashion-MNIST & labelling: the 10 class labels are permuted & 2 & 200 & 240 & second moment (low-rank $P$) \\
E4b & CIFAR-10 & labelling (two groupings into 3 classes) and classes held & 8 & 40 & 866 & both moments (full) \\
E5c & CelebA & labelling: which attributes the 4 binary labels read & 32 & 256 & 509 & both moments (low-rank $P$) \\
\bottomrule
\end{tabular}

  \caption{The five main testbeds. Clients in a cluster share a data distribution; the
  clusters are never shown to CondFL. ``Statistic'' is the one each testbed was trained with
  under DP-SGD. The public embedding $\phi$ (width 16) is trained on a disjoint public corpus:
  EMNIST letters~\cite{cohen2017emnist} for E3a and E3b, CIFAR-10 for E1, CIFAR-100 for E4b,
  FFHQ~\cite{karras2019ffhq} for E5c.}
  \label{tab:testbeds}
\end{table*}

\section{Results}\label{sec:results}
The results are in two parts. The first three subsections are without privacy mechanisms. They examine
whether the conditioned model uses the distributional information in the statistic or only the identity
of the client (Section~\ref{sec:fingerprint-or-identifier}), which statistics carry that information
(Section~\ref{sec:statistics}), and how CondFL compares with Oracle as the number of clusters grows
(Section~\ref{sec:many-clusters}). The last three subsections add privacy: the cost in accuracy of
releasing the statistic at a budget $\varepsilon_s$ (Section~\ref{sec:release-cost}), the accuracy of
all methods under DP-SGD at a gradient budget $\varepsilon_g$ (Section~\ref{sec:dpsgd}), and what a
membership-inference attack obtains from the trained models (Section~\ref{sec:mia}).

\subsection{Distributional fingerprint or client identifier}\label{sec:fingerprint-or-identifier}
Every training row of a client carries the same conditioning vector, the client's distributional
fingerprint, and so does every row on which
the client is evaluated. A model can therefore treat the vector as a client identifier and learn each
client's labelling separately, without using what the vector says about the client's data. Accuracy
measured with the client's own vector cannot distinguish the two cases. We separate them by reading
the same trained model a second time: at evaluation the client's vector is replaced by a
\emph{held-out} realisation, computed from an independent sample of the client's distribution that
entered neither training nor the training statistic. A model that uses the distributional information
in the vector is unaffected by the replacement; a model that relies on the identifier loses what it
gained. Such a model is fitted to the particular vector of each client. It remains accurate on new rows
of the client, but not when the client's statistic is computed anew.

As a control we train a separate model in which the statistic is replaced by a \emph{random key}, a
per-client vector of random numbers drawn independently of the data and scaled to the magnitude of the
statistic. Its configuration is selected in the same way as for the statistic, and its held-out reading
uses an independent draw of the key. The key carries no information about the client's data, so
whatever accuracy it adds comes from identification.

\begin{figure}
  \centering
  \includegraphics[width=\columnwidth]{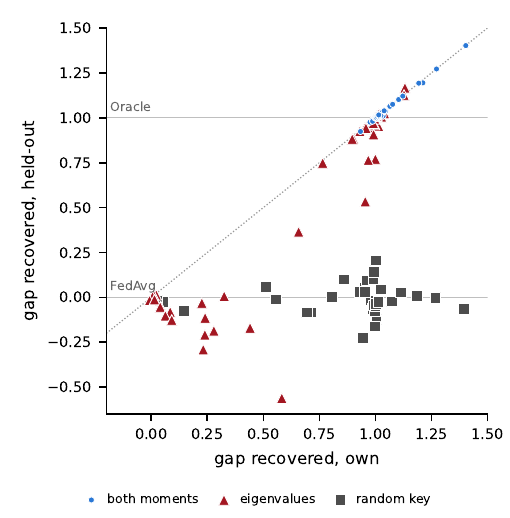}
  \caption{Share of the FedAvg-to-Oracle gap recovered when the model is read on the
  client's own statistics ($x$) and on a held-out realisation of them ($y$), trained without DP;
  one point per testbed. Statistics that carry distributional information lie on the diagonal;
  ones that only identify the client lie on the FedAvg line. ``Both moments'' is
  the client's first and second moment, ``eigenvalues'' the scaled spectrum of the second
  moment, and the random key a per-client vector of random numbers drawn independently of the data. For this figure,
  configurations are selected on the own reading for every statistic, the random key included. One random-key point lies below the frame.}
  \label{fig:own-vs-heldout}
\end{figure}

Figure~\ref{fig:own-vs-heldout} shows both readings for models trained without DP, on the 49 FLICS
testbeds of Section~\ref{sec:setup} and on CelebA with 4 to 256 clusters. Accuracy is expressed as the
share of the gap between FedAvg and Oracle that is recovered: 0 is the accuracy of FedAvg and 1 that of
Oracle. With the random key the model recovers the whole
gap on its own reading on every CelebA testbed and at least half of it on 24 of the 28 FLICS testbeds
where the control was run, and next to nothing on the held-out reading (between $-0.22$ and $0.21$, with one
testbed far below). The model has thus learned from the key alone which labelling each client follows.
A model that only identifies its clients can therefore match the accuracy of Oracle on the own reading,
and on that reading alone it cannot be told apart from a model that uses distributional information.

The statistic built from both moments recovers the gap on both readings. Its held-out reading is at
least 0.92 on every testbed and never more than 0.02 below its own reading; values above 1 are testbeds where CondFL exceeds Oracle.
The eigenvalues of the second moment, which the figure also shows, behave like an
identifier on some testbeds. Where the class labels are permuted (E3b), what they recover on the own
reading is lost on the held-out one, for example $0.58$ against $-0.56$ on one Fashion-MNIST testbed.
Because the own reading cannot show such cases, the held-out reading is the one we report.

\subsection{Comparison of statistics}\label{sec:statistics}
Table~\ref{tab:statistic-head} compares four statistics as conditioning input, for models trained
without DP. It reports the share of the gap between FedAvg and Oracle that CondFL recovers on the
held-out reading, the measure of Figure~\ref{fig:own-vs-heldout}.

With the second moment, alone or together with the first, CondFL reaches the accuracy of Oracle on all
testbeds. On each of the 49 FLICS testbeds it recovers at least 0.9 of the gap, and on CelebA it is more
accurate than Oracle, which the table shows as a value above 1.

The first moment alone is sufficient only for some kinds of heterogeneity. Where clusters hold
different classes (E1) or different inputs (E2a), CondFL with the first moment recovers at least 0.9 of
the gap on all 13 testbeds. Where clusters label the same inputs differently, that is under concept
shift (E3a), permuted labels (E3b) and the combination of concept shift with different classes (E4b),
it stays below 0.9 on all 36 testbeds. On CelebA it recovers 0.97 of the gap. The eigenvalues are
sufficient on 12 of the 13 testbeds with concept shift, on none of the 20 with permuted labels, and
CondFL does not train with them on CelebA.

The two forms of the map give the same accuracy. With the low-rank map CondFL has between 0.3 and 1\%
more parameters than FedAvg, and with the full map 7 to 9\% more (medians over the testbeds). In the
following sections CondFL uses the moment statistics listed in Table~\ref{tab:testbeds}.

\begin{table}
  \centering
  \small
  \begin{tabular}{ll rr rr}
\toprule
 & & \multicolumn{2}{c}{FLICS} & \multicolumn{2}{c}{CelebA} \\
\cmidrule(lr){3-4}\cmidrule(lr){5-6}
statistic & trained map & held-out & size+\% & held-out & size+\% \\
\midrule
first moment & full matrix & 0.01$^{*}$ & 0.6 & 0.97 & 0.7 \\
eigenvalues & full matrix & 0.88$^{*}$ & 0.6 & 0.01$^{*}$ & 0.7 \\
second moment & full matrix & 1.01 & 8.0 & 1.12 & 7.3 \\
second moment & low-rank $P$ & 1.00 & 0.4 & 1.12 & 0.3 \\
second moment & low-rank $Q$ & 1.00 & 0.3 & 1.10 & 0.3 \\
both moments & full matrix & 1.01 & 8.6 & 1.12 & 8.0 \\
both moments & low-rank $P$ & 1.00 & 1.0 & 1.12 & 1.0 \\
both moments & low-rank $Q$ & 1.00 & 0.9 & 1.12 & 1.0 \\
\bottomrule
\end{tabular}

  \caption{Statistics and forms of the map, trained without DP: share of the
  FedAvg-to-Oracle gap recovered on the held-out reading (median over the 49 FLICS testbeds;
  CelebA with 32 clusters) and the trainable parameters added to the model (size+\%). The statistic
  enters the model through a linear map that is either trained in full or factorised at rank 10
  as $QP$ with one factor trained and the other fixed. ``Second moment'' is the centred second moment truncated to its
  leading components, ``eigenvalues'' its scaled spectrum.
  $^{*}$ below 0.9; for FLICS, on some of the testbeds.}
  \label{tab:statistic-head}
\end{table}

\subsection{Number of clusters}\label{sec:many-clusters}
\begin{figure}
  \centering
  \includegraphics[width=\columnwidth]{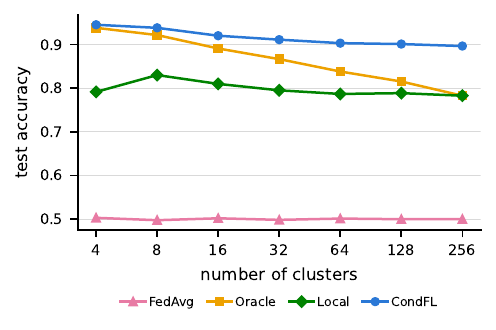}
  \caption{Test accuracy against the number of clusters on CelebA, trained without DP.
  The number of clients is fixed, so clients per cluster fall as clusters multiply; at 256
  clusters each cluster is one client, so Local and Oracle are the same model. CondFL is on the held-out reading.}
  \label{fig:clusters}
\end{figure}

Figure~\ref{fig:clusters} shows the test accuracy of the four methods on E5c, trained without DP, for
every $L$ from 1 to 7, that is for 4 to 256 clusters. As described in Section~\ref{sec:setup}, each step
in $L$ changes two things: every client has one more label to predict, and the 256 clients are divided
among twice as many clusters. The first change concerns all methods. The second concerns only Oracle,
whose models each have half as many clients to train on after every step. Local trains on the data of
one client at every $L$, and FedAvg and CondFL train on all clients at every $L$.

The accuracy of Local changes little. It lies between 0.78 and 0.83 at every $L$ and shows no trend,
which indicates that the additional labels alone do not make the task much harder. The accuracy of
Oracle falls steadily, from 0.938 with 4 clusters to 0.783 with 256. There every cluster is a single
client, and Oracle is the same as Local. CondFL falls less, from 0.945 to 0.897, and the difference
between CondFL and Oracle grows with the number of clusters: it is 0.007 with 4 clusters, 0.044 with 32
and 0.114 with 256. Oracle thus loses accuracy mainly because its data are divided among more models,
which does not happen to the single model of CondFL. FedAvg is at chance at every $L$, by construction.
All other experiments use $L = 4$, with 32 clusters.

The construction of E5c has two elements, the choice of attribute for each label and the negation of the
labels. Two other constructions examine them separately (Appendix~\ref{app:e5ab}). E5a has the choice of
attribute alone, without any negation, so that FedAvg is not at chance there (0.70 to 0.77). E5b has, in
addition to the choice of attribute, a negation of every label separately. On both, the difference
between CondFL and Oracle grows with the number of clusters as on E5c, to 0.113 on E5a and 0.115 on E5b
with 256 clusters.

\subsection{Cost of releasing the statistic}\label{sec:release-cost}
\begin{figure}
  \centering
  \includegraphics[width=\columnwidth]{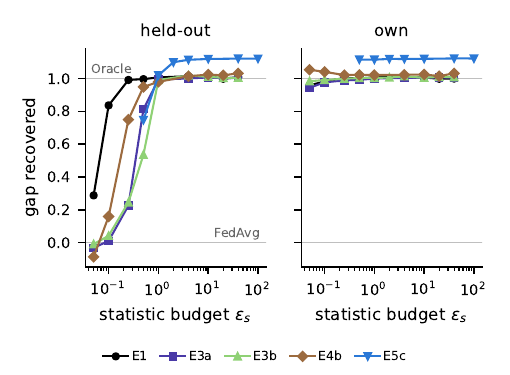}
  \caption{Cost of releasing the statistic at budget $\varepsilon_s$, with training
  without DP-SGD: share of the FedAvg-to-Oracle gap recovered on the five main testbeds, read on
  a held-out realisation of the released statistic (left) and on the client's own released
  statistic (right). Values above 1 are above Oracle.}
  \label{fig:release-cost}
\end{figure}

To get an idea about what a noised release costs in accuracy, we train CondFL without DP-SGD on
a statistic released at budget $\varepsilon_s$, with $\varepsilon_s$ between 0.05 and 100. For the held-out reading, the statistic is computed from the
independent sample and released with a fresh noise draw. Figure~\ref{fig:release-cost} shows both
readings on the five main testbeds.

On the held-out reading, the accuracy at $\varepsilon_s = 10$ is within 0.01 of the accuracy with the
clean statistic on all five testbeds. This holds down to $\varepsilon_s = 1$ on the four FLICS testbeds
and down to $\varepsilon_s = 2$ on CelebA (0.903 against 0.911). With a smaller budget the accuracy falls
towards that of FedAvg. At $\varepsilon_s = 0.05$ CondFL is no better than FedAvg on E3a, E3b and
E4b. E1 tolerates the most noise: at $\varepsilon_s = 0.25$ the accuracy is 0.677 against 0.680 with the
clean statistic, and at $0.05$ it is 0.517, still above the 0.452 of FedAvg.

The own reading does not show this fall. Read with the released statistic it was trained on, the model
stays within about 0.01 of its accuracy with the clean statistic at every $\varepsilon_s$ on every
testbed. On E3b at $\varepsilon_s = 0.05$, for example, the accuracy is 0.901 on the own reading and
0.511 on the held-out reading. With this much noise the released vector says little about the client's
data, but the noise is drawn once per client and is the same in every round, so the vector still
identifies the client, as the random key does
(Section~\ref{sec:fingerprint-or-identifier}). An evaluation on the own reading alone would conclude
that the release costs nothing at any $\varepsilon_s$. All experiments under DP-SGD below use
$\varepsilon_s = 10$.

\subsection{Privacy--accuracy trade-off under DP-SGD}\label{sec:dpsgd}
\begin{figure*}
  \centering
  \includegraphics[width=\textwidth]{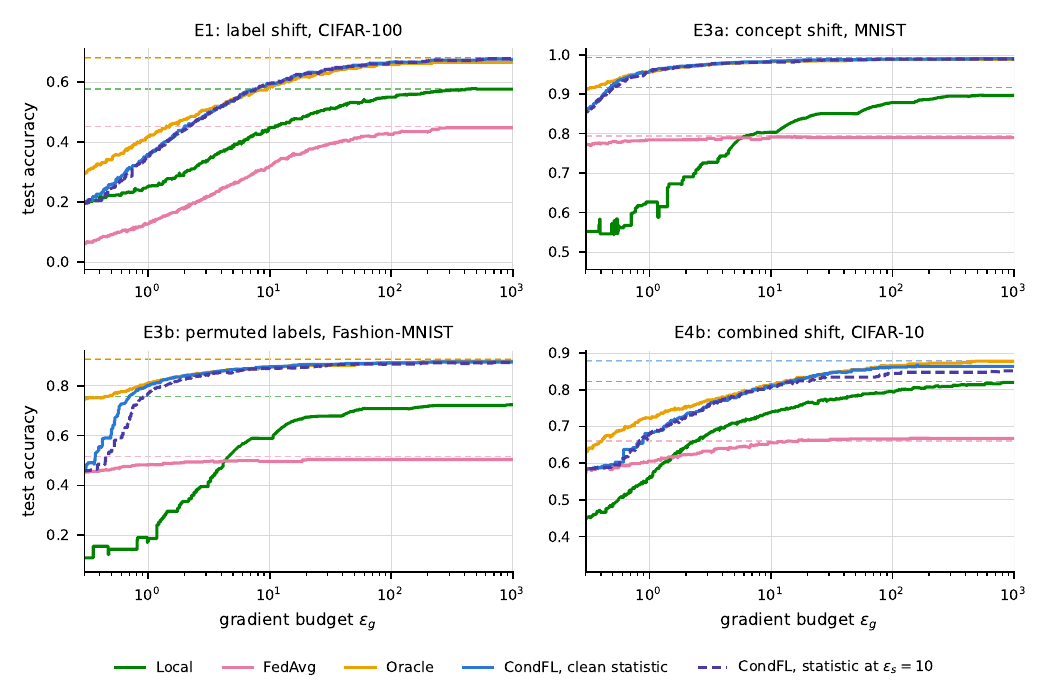}
  \caption{Test accuracy against the gradient budget $\varepsilon_g$ under DP-SGD on the
  four FLICS testbeds. CondFL with a released statistic additionally spends $\varepsilon_s = 10$,
  which the $x$ axis does not include. Each curve is the configuration and epoch with the best
  validation accuracy within the budget, at least three seeds, reported on test; CondFL is read
  on a held-out realisation of the statistic. Thin dashed lines: the level each method reaches
  without DP-SGD.}
  \label{fig:dpsgd-flics}
\end{figure*}

\begin{figure}
  \centering
  \includegraphics[width=\columnwidth]{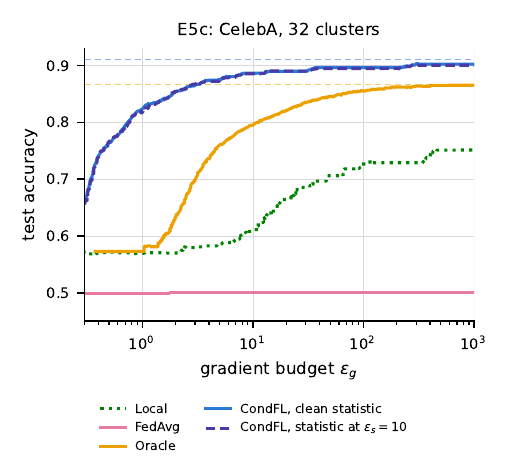}
  \caption{As Figure~\ref{fig:dpsgd-flics}, on the CelebA testbed with 32 clusters. Local
  (dotted) is estimated with less precision and is shown for comparison only.}
  \label{fig:dpsgd-e5c}
\end{figure}

Figures~\ref{fig:dpsgd-flics} and~\ref{fig:dpsgd-e5c} show the test accuracy of the four methods trained
under DP-SGD, against the gradient budget $\varepsilon_g$. Table~\ref{tab:headline} lists the accuracies
at $\varepsilon_g \le 10$, and Table~\ref{tab:operating-points} in the appendix those at budgets from 1
to 1000.

CondFL has two privacy budgets, and they are reported separately. The gradient budget $\varepsilon_g$,
which all four methods spend, is the horizontal axis of the figures, and the methods are compared at
equal $\varepsilon_g$. The budget of the statistic, $\varepsilon_s$, is spent by CondFL and is also
charged to Oracle, whose clusters are assumed to be found from the same released fingerprints
(Section~\ref{sec:setup}). For these two methods a comparison at equal $\varepsilon_g$ is therefore a
comparison at nearly equal total budget: at $\varepsilon_g \le 10$ the composed budget is between 15.0
and 15.9 for CondFL and between 15.8 and 15.9 for Oracle. At a total budget of at most 16 for both, the
comparison is the same (Appendix~\ref{app:total-budget}): CondFL is within 0.01 of Oracle on the four
FLICS testbeds and 0.09 ahead on E5c. FedAvg and Local spend only
$\varepsilon_g$, and we compare CondFL with them at equal total budget at the end of this section.
CondFL is shown for two cases: the statistic released at $\varepsilon_s = 10$, and the clean statistic.
The numbers quoted below are for $\varepsilon_s = 10$.

CondFL is more accurate than FedAvg on every testbed and at every budget from $\varepsilon_g = 1$ upward. At
$\varepsilon_g \le 10$ (Table~\ref{tab:headline}) the difference is 0.27 on E1, 0.19 on E3a, 0.38 on
E3b, 0.15 on E4b and 0.39 on E5c. A larger budget does not close it: on E3a, E3b and E5c the accuracy
of FedAvg changes by at most 0.022 between $\varepsilon_g \le 1$ and $\varepsilon_g \le 1000$, because
one model without conditioning cannot follow labellings that differ between clusters, whatever the
noise. Only at the smallest budgets in Figure~\ref{fig:dpsgd-flics}, below $\varepsilon_g = 1$, does
CondFL come down to the accuracy of FedAvg, on E3b and E4b. Local is shown in the figures for
comparison; CondFL is more accurate than Local as well, on every testbed at every budget from
$\varepsilon_g = 1$.

Compared with Oracle, the result on the four FLICS testbeds depends on the budget. At
$\varepsilon_g \le 1$ Oracle is ahead by 0.07 on E1 and by 0.04 on E3b and E4b, while on E3a the two are
equal (0.958 against 0.956). Below $\varepsilon_g = 1$ the lead of Oracle is larger still on E3b and E4b,
where CondFL is at the accuracy of FedAvg (Figure~\ref{fig:dpsgd-flics}) and so gains nothing from the
statistic. We have not established why CondFL needs a larger budget than Oracle on these testbeds. At
$\varepsilon_g \le 3$ CondFL is within 0.02 of Oracle on all four
testbeds, and at $\varepsilon_g \le 10$ within 0.01: it is above Oracle on E1 (0.593 against 0.582) and
between 0.002 and 0.006 below on the other three. At larger budgets CondFL stays about 0.01 above Oracle
on E1, within 0.002 of it on E3a, and at most 0.007 below it on E3b. On E4b it falls behind from
$\varepsilon_g \le 30$ and reaches 0.851 against 0.877 at $\varepsilon_g \le 1000$. Without DP-SGD
CondFL reaches 0.882 on E4b, so this shortfall arises under DP-SGD. About half of it comes from the
release, as described below. For the other half, an additional run with gradient clipping but without
noise, not reported here, shows the same loss of accuracy, which points to per-example clipping as the cause.

Eight further FLICS testbeds, four with concept shift and four with permuted labels, show the same
pattern (Appendix~\ref{app:further-flics}). At $\varepsilon_g \le 1$ Oracle is ahead on all eight and
CondFL is at the accuracy of FedAvg. At $\varepsilon_g \le 10$ CondFL is within 0.02 of Oracle on seven
of them, and at $\varepsilon_g \le 30$ within about 0.02 on all eight.

On E5c, with 32 clusters, CondFL is more accurate than Oracle at every budget, and the difference grows
as the budget shrinks: 0.901 against 0.865 at $\varepsilon_g \le 1000$, 0.886 against 0.795 at
$\varepsilon_g \le 10$, 0.868 against 0.700 at $\varepsilon_g \le 3$ and 0.817 against 0.573 at
$\varepsilon_g \le 1$. Without DP-SGD CondFL is 0.044 above Oracle on this testbed
(Section~\ref{sec:many-clusters}), about as much as under DP-SGD at the largest budgets; at small budgets
the difference is several times larger.

Finally, the two CondFL curves in each figure compare the clean statistic with the statistic released at
$\varepsilon_s = 10$. On E1, E3a, E3b and E5c the two accuracies differ by at most 0.005 at every budget
from $\varepsilon_g \le 3$; at $\varepsilon_g \le 1$ the released statistic gives 0.03 less on E3b and
0.01 less on E1. On E4b the two agree up to $\varepsilon_g \le 10$ and separate at larger budgets, where
the released statistic gives between 0.011 and 0.018 less (0.851 against 0.864 at
$\varepsilon_g \le 1000$). Without DP-SGD the release at $\varepsilon_s = 10$ had no such cost on E4b
(Section~\ref{sec:release-cost}).

FedAvg and Local do not use the fingerprints, so their total budget is $\varepsilon_g$, whereas that of
CondFL with $\varepsilon_s = 10$ is at least 10.7 on the FLICS testbeds and 11.7 on E5c. CondFL has no
result below these totals. At an equal total budget (Appendix~\ref{app:total-budget}) CondFL is more
accurate than FedAvg and than Local on all five testbeds at every total budget of 12 or more.

The comparison with Oracle rests on the assumption that the clusters are found from the released
fingerprints. If the clusters were known publicly, Oracle would spend only its gradient budget, like
FedAvg. Compared in that way, CondFL is still ahead of Oracle on E5c at every total budget at which it
has a result, by 0.05 at a total of 12, 0.07 at 16 and 0.04 at 100. On the FLICS testbeds it would be
behind Oracle at a total of 16, by 0.004 on E3a, 0.010 on E3b, 0.013 on E1 and 0.019 on E4b; at a total
of 30 it would be within 0.006 of Oracle on E1, E3a and E3b, and 0.013 below on E4b.

\subsection{Membership inference}\label{sec:mia}
As an empirical check of the two privacy budgets we attack CondFL models with membership inference, on
the four FLICS main testbeds. Table~\ref{tab:mia-main} gives the true-positive rate (TPR) of the attack
at a false-positive rate (FPR) of 1\%; an attack that learns nothing has a TPR of 1\%. The models are
trained without DP-SGD and under DP-SGD at $\varepsilon_g = 10$, in both cases with the clean statistic
and with the statistic released at $\varepsilon_s = 10$. For each testbed and each of these four cases we
train a fleet of 65 models, each on a random subset of the records, so that every record is in the
training set of about 69\% of the models. Each model is attacked in turn with the other 64 as shadow
models. We ran eight attacks and report the one whose estimate has the least noise,
BASE~\cite{lassila2025base}; the comparison below comes out the same with each of the eight.
Appendix~\ref{app:mia} gives further details and the results with confidence intervals.

Under DP-SGD the TPR is between 1.2\% and 1.5\%, and it is the same with the clean and with the released
statistic: the two differ by less than 0.01 percentage points on every testbed, and the confidence
interval of the difference includes zero. Averaged over the four testbeds, the release changes the
logarithm of the TPR by $-0.003$, with a 95\% interval from $-0.013$ to $+0.007$. Without DP-SGD the TPR is between 3.3\% and 11.0\% on three of the four
testbeds, and again the same with and without the release. On E3a it is 1.2\% in all four cases. The
model hardly overfits on this testbed (without DP-SGD its accuracy is 1.000 on members and 0.993 on
non-members), so there is little for an attack to find. In these measurements the protection of
membership comes from DP-SGD, and we find no effect of the noise on the statistic. The measurements are
not a guarantee: with the clean statistic the analysis of DP-SGD does not apply, and CondFL has no
formal budget (Section~\ref{sec:privacy}).

\begin{table}
  \centering
  \small
  \begin{tabular}{l cc cc}
\toprule
 & \multicolumn{2}{c}{without DP-SGD} & \multicolumn{2}{c}{DP-SGD, $\varepsilon_g = 10$} \\
\cmidrule(lr){2-3}\cmidrule(lr){4-5}
testbed & clean & $\varepsilon_s{=}10$ & clean & $\varepsilon_s{=}10$ \\
\midrule
E1 CIFAR-100 & 11.0 & 10.9 & 1.5 & 1.5 \\
E3a MNIST & 1.2 & 1.2 & 1.2 & 1.2 \\
E3b Fashion-MNIST & 3.3 & 3.3 & 1.3 & 1.3 \\
E4b CIFAR-10 & 3.7 & 3.7 & 1.2 & 1.2 \\
\bottomrule
\end{tabular}

  \caption{Membership inference against CondFL on the four FLICS main testbeds: true-positive
  rate (TPR) in percent at a false-positive rate (FPR) of 1\%, for models trained without DP-SGD and under DP-SGD,
  with the clean statistic and with the statistic released at $\varepsilon_s = 10$. A value of 1.0 is
  an attack that learns nothing.}
  \label{tab:mia-main}
\end{table}

\section{Discussion and limitations}\label{sec:discussion}
Without privacy, CondFL and Oracle are equally accurate on the four FLICS main testbeds, to within 0.005.
These tasks are simple enough for Oracle to solve them well with the data of a single cluster, so that
nothing is gained by sharing a model across clusters. We added the CelebA testbed because it is a harder task when the data are scarce. As the number of clusters grows, each model of Oracle has fewer records and its accuracy
falls, while CondFL trains a single model on all records and leads by 0.007 with 4 clusters and by 0.114
with 256 (Section~\ref{sec:many-clusters}). In CondFL the convolutional layers are shared by all clients
and the fingerprint enters only at the first fully connected layer, so what the model learns about the
inputs is learned from the records of all clients, also when the clients label them differently.

Sharing a representation across heterogeneous clients is not specific to CondFL.
FedPer~\cite{arivazhagan2019fedper} and FedRep~\cite{collins2021fedrep} train base layers that are shared
by all clients together with a personal head for each client; FedRep starts from the observation that
clients often share a representation of the inputs while their heterogeneity is concentrated in the
labels. pFedFDA~\cite{mclaughlin2024pfedfda} trains shared representation layers and adapts a generative
classifier to the feature distribution of each client. pFedHN~\cite{shamsian2021pfedhn} generates the
model of each client with a shared hypernetwork, from an embedding learned for that client. Under
differential privacy, a shared
representation with per-client parameters has been analysed for linear
models~\cite{jain2021dppersonalization,snedeker2025private} and trained for image classification, where
it was more accurate than applying differential privacy to the whole model~\cite{shen2023share}; these
three works give guarantees at the level of the user. In all of these methods every client keeps a part
of the model for itself, fitted to its own data. In CondFL the head is shared as well. Clients differ
only in the fingerprint they give to it, and no part of the model is trained on the data of a single
client. Further work on privacy and heterogeneity includes Bietti et
al.~\cite{bietti2022personalization}, who show that a model which interpolates between local and global
learning improves the trade-off between privacy and accuracy, Hu et al.~\cite{hu2023private}, who
formalise privacy at the level of the task for multi-task learning, and Noble et
al.~\cite{noble2022dpscaffold}, who address heterogeneity in the private training of a single model
without personalising it.

Under DP-SGD the lead of CondFL on CelebA with 32 clusters grows as the budget shrinks, from 0.04 at the
largest budgets to 0.09 at $\varepsilon_g \le 10$ and 0.24 at $\varepsilon_g \le 1$
(Section~\ref{sec:dpsgd}); if Oracle is not charged for the fingerprints, the lead is between 0.04
and 0.07. This is consistent with the general property that, for a given budget, a model
loses more accuracy to the noise the fewer records it is trained on (Section~\ref{sec:background}):
dividing the data among 32 models costs more under privacy than without it.

The FLICS testbeds do not show this. From moderate budgets CondFL matches Oracle, within 0.01 at
$\varepsilon_g \le 10$, and within about 0.02 if Oracle is not charged for the fingerprints, which we regard as a favourable
result, since Oracle is given the clusters and
CondFL is not. At small budgets Oracle is ahead on three of the four testbeds, by 0.04 to 0.07 at
$\varepsilon_g \le 1$, although each of its models is trained on between a half and a twentieth of the
data. The amount of data does not explain this. Below $\varepsilon_g = 1$ CondFL falls to the accuracy of
FedAvg on two of the testbeds, which means that it has not learned to use the fingerprint. We conjecture
that learning the conditioning is itself costly under gradient noise, whereas each model of Oracle has
the simpler task of a single cluster, and that on tasks for which the data of one cluster suffice this
cost outweighs the benefit of the larger pool. We have not tested this conjecture.

We have not examined how the form of the map affects training under DP-SGD. DP-SGD adds noise of the
same standard deviation to every trained parameter, so the norm of the noise grows with the square root
of the number of parameters, while the gradient of a record is clipped to the same norm whatever that
number is.
The full matrix has a number of parameters that grows with the square of the dimension
of the rows; on the smallest FLICS models it adds up to 1.5 times the parameters of the model. The
low-rank map, in which only one factor is trained, was designed to avoid this, and with $Q$ trained its
size does not depend on that dimension. In our experiments, at an embedding of width 16, this made no
visible difference: the testbeds trained with the full matrix and those trained with the low-rank map
both match Oracle from moderate budgets. With a wider embedding the full matrix would be much larger,
and we expect the low-rank map to be of benefit there. Examining this is future work.
The conditioning input could also modulate the convolutional layers, as in FiLM~\cite{perez2018film}; the
CondFL paper reports that this was slightly less accurate than conditioning the fully connected
layer~\cite{brannvall2026flics_arxiv}, and we have not tried it under differential privacy.

\paragraph{Secure aggregation.}
In CondFL the clients send only ordinary model updates; no cluster assignments, similarity scores or
statistics leave a client~\cite{brannvall2026flics_arxiv}. The method can therefore be run under secure
aggregation~\cite{bonawitz2017secagg}, which hides the individual updates, with the noise of DP-SGD added
once to their sum. The fingerprint is computed from the records and is released with a budget of its own
(Section~\ref{sec:privacy}).

Methods that group clients must compare the clients' updates, models or losses, which secure aggregation
hides, or have each client report a choice of group, which reveals information about its data. Listo
Zec et al.~\cite{listozec2024ppdl} address this in decentralised learning by combining secure
aggregation with a multi-armed bandit, so that a node selects its collaborators from aggregated models
only. Malekmohammadi et al.~\cite{malekmohammadi2025dpclustered} address it for clustered federated
learning with a guarantee at the level of the record, where the noise makes the clustering of earlier
methods unreliable. They cluster the clients on noised model updates and loss values, and release each
client's choice of cluster through an exponential mechanism. On testbeds with four clusters their method
comes close to an oracle that knows the clusters. In their work, and in that of Liu et
al.~\cite{liu2022privacysilo} on per-client models, each client adds noise to its own update and the
server is not trusted, whereas in ours the noise is added once to a securely aggregated sum. Privacy
budgets are therefore not comparable between these works and ours.

\paragraph{Privacy budgets.}
The accuracy in our experiments is determined by the gradient budget $\varepsilon_g$. The budget
$\varepsilon_s$ of the fingerprint has little effect on it: at $\varepsilon_s = 10$ the accuracy with the
released fingerprint is within 0.01 of the accuracy with the clean fingerprint when training is not
private, and within 0.005 under DP-SGD on four of the five testbeds from $\varepsilon_g \le 3$. The budget $\varepsilon_s$ does add
to the guarantee: with $\varepsilon_g \le 10$ the composed budget increases from 10 to about 16. We
report results under DP-SGD at $\varepsilon_s = 10$ only. Budgets of this size are common for models
trained from scratch with DP-SGD, where a budget of at most 1 often costs too much accuracy and a budget
of at most 10 is the usual goal~\cite{ponomareva2023dpfy}. Our gradient budget is within that goal; the
total, with the fingerprint, is above it, which is the range in which the same guide recommends an
empirical audit in addition to the guarantee. The membership-inference measurements of
Section~\ref{sec:mia} serve that purpose.

Membership-inference attacks were equally successful with and without the noise on the fingerprint
(Section~\ref{sec:mia}). The fingerprint is an aggregate over all records of a client and reaches the
model only through training, so a single record can be expected to contribute little through it. An
attack gives only a lower bound on what a model leaks. The comparison therefore does not replace the
guarantee, which requires the noise on the fingerprint.

\paragraph{Held-out evaluation.}
For a client that keeps the fingerprint it was trained with, it makes no difference whether the model
uses the distributional information in the fingerprint or uses the fingerprint only as a client
identifier: in both cases the client obtains the accuracy of the own evaluation on new data. The
difference appears when the fingerprint changes, because the client computes it again from newer data,
because it is released again with fresh noise, or because the client joins after training. A model that
uses the distributional information treats the new fingerprint like those of clients with similar data.
A model that has learned one identifier per client does not recognise the new fingerprint; such a model is in effect a model with a separate head for each client, and would have to be retrained. The held-out evaluation
measures the accuracy in this situation, which is why we report it. The release at a small
$\varepsilon_s$ is an example: every noise draw gives the same client a different vector, and a model
fitted to one draw fails on the next, although the client's data have not changed
(Section~\ref{sec:release-cost}).

In our simulation the held-out fingerprint is computed from validation data of other clients of the same
cluster, which requires the cluster membership and the data of several clients. A federation has
neither. There, a client would set aside part of its own data and compute a second fingerprint from it.
We have not evaluated this variant, and in this paper the held-out evaluation is an instrument for
examining the conditioning mechanism, not a step of the method.

CondFL was originally introduced with eigenvalue statistics~\cite{brannvall2026flics_arxiv}. Its models were
evaluated with the statistics of their training data, which corresponds to a client that keeps its
fingerprint.
In our set-up eigenvalue statistics did not pass the held-out evaluation when class labels are
permuted (Section~\ref{sec:statistics}), which is why DP-CondFL uses the moments.

\paragraph{Limitations.}
Our experiments simulate the federation on one machine, which is sufficient for measuring the accuracy
at a given privacy budget. A deployment would run a secure aggregation protocol~\cite{bonawitz2017secagg}.
Such a protocol works with finite precision, so the noise mechanism is a discretised one and has to be
accounted for as such, for example with the distributed discrete
Gaussian~\cite{kairouz2021distributed} or the Skellam mechanism~\cite{agarwal2021skellam}, which were
designed for this setting, and it adds communication and computation that we have not measured. An implementation with homomorphic
aggregation, for example under CKKS, is future work.

We compare DP-CondFL with FedAvg, Local and Oracle, and with no other private method for heterogeneous clients.
The two closest are the clustered method of Malekmohammadi et
al.~\cite{malekmohammadi2025dpclustered}, which has a guarantee at the level of the record, and the shared
representation with personal heads of Shen et al.~\cite{shen2023share}, which has one at the level of the
user. Oracle shows what a clustered method could reach at best under our trust model. How close an
actual clustered method would come remains to be measured, as does the accuracy of methods with personal
heads. In a federation whose clients never change, a random key per client is a further alternative that
spends no budget $\varepsilon_s$; we have not trained it under DP-SGD.

With $\varepsilon_s = 10$ no result with a released fingerprint has a total budget below 10.7. The
reported budgets also cover a single training run only. We select the configuration and the stopping epoch on
validation data and do not account for the privacy cost of this
selection~\cite{papernot2022hyperparameter}. Every reported accuracy is the best among several
configurations, which favours all methods in the same way. The guarantee is at the level of the record:
it does not protect properties of a client as a whole, and it assumes that the nominal number of
records per client is public.

All testbeds are image classification with clients of equal size, and their heterogeneity is constructed.
The method relies on a public
embedding from a domain close to that of the clients' data~\cite{tramer2021better}; we have not tested it outside these
conditions. Every cluster that we evaluate is also present in training, so the held-out evaluation excludes
a model that identifies its clients but not one that only recognises the clusters it was trained on. The fingerprint is computed once. A client whose data change over time would have to release
a new fingerprint, which spends budget again.

\section{Conclusion}\label{sec:conclusion}
DP-CondFL conditions one model for all clients on a fingerprint of each client's data distribution. The
fingerprint is released once with Gaussian noise, the model is trained with DP-SGD, and the two compose
to a guarantee at the level of the record. The fingerprint needs a budget of its own although it does
not leave the client. In a simulated federation, DP-CondFL is more accurate than FedAvg on five testbeds
from $\varepsilon_g = 1$. On the four testbeds with 2 to 20 clusters it matches, from moderate budgets,
an oracle that is told the clusters and trains one model for each, and on the testbed with 32 clusters,
where a model per cluster has little data, it is more accurate than this oracle at every budget. The
oracle is charged the budget of the fingerprints, from which its clusters are assumed to be found; if
it is not, it is up to 0.02 ahead on the four testbeds, and DP-CondFL remains ahead on the testbed with
32 clusters. These
accuracies are measured with fingerprints that the model has not seen. A random key in place of the
fingerprint recovers most of this accuracy with the keys seen in training and little or none of it with new keys, so
an evaluation with held-out fingerprints is needed to tell a model that uses distributional information
from one that identifies its clients. Releasing the fingerprint at $\varepsilon_s = 10$ costs little
accuracy. Three questions remain open: why DP-CondFL falls behind the oracle at small budgets, how it
compares with private clustered and personalised methods, and how it performs when it is implemented
with an actual secure aggregation protocol instead of simulated.

\appendix

\section*{Ethical Considerations}
This work uses public data sets only: MNIST, Fashion-MNIST, EMNIST, CIFAR-10, CIFAR-100, CelebA and FFHQ,
under the terms on which they are published for research. No data were collected and no human subjects
were involved, and the work was therefore not submitted to an ethics review board. CelebA and FFHQ
contain photographs of real people, and the attribute annotations of CelebA include subjective and
sensitive judgements. We use these attributes only as labels from which to construct tasks that differ
between clients. We train no model to identify a person, and we release no trained model.

The membership-inference attacks in this paper were run only against models that we trained ourselves on
these public data, in order to compare the leakage of two variants of the method. The purpose of the
method is to reduce what a jointly trained model reveals about the records of individuals. The main risk
we see is that its guarantee is taken for more than it is. The budgets at which we report results are
large, the guarantee is at the level of the record and does not protect properties of an organisation as
a whole, and the federation and the secure aggregation are simulated
(Section~\ref{sec:discussion}). The method should not be applied to sensitive data on the strength of
this paper alone.

\section*{Open Science}
All data sets used in this work are public. We release a simplified version of the code and methods
of this paper, applied to the comparison of CondFL and FedAvg on testbed E3b. It builds the federation,
computes the distributional fingerprints, clean or released at a budget $\varepsilon_s$ with the privacy
accounting of Section~\ref{sec:privacy}, and trains the two methods in the clear or with DP-SGD. CondFL
can be conditioned on the fingerprint or on a random key and is evaluated with the own and the held-out
statistic. Configurations and epochs are selected on validation and test accuracy is reported, as in
Section~\ref{sec:setup}. The repository states the accuracies it reproduces, which agree with those reported
for E3b in this paper; the complete example runs in about 1.5 hours on a single GPU with 11 GB of memory.
The link to the code is given on the first page. It does not include the Local and Oracle references, the membership-inference
audit, the other testbeds or the search over hyper-parameters. We do not release the trained models: every
model is evaluated at many points along its training, and storing the models at all of these points is not
feasible.

\section*{AI Use}
The author used Claude (Anthropic; models Claude Opus 5.5 and Claude Fable 5.2), through Claude Code, to write and run the code of the experiments
and of the analysis that produces the figures and tables, to search and summarise literature, to check
citations against their sources, and to draft and edit the text of the paper, including the appendices,
from the author's outlines, instructions and review comments. No AI-generated images are used. The
research questions, the design of the method and of the experiments, and the conclusions are the
author's own. The author has reviewed and verified the content of the paper and takes full
responsibility for it.

\bibliographystyle{ACM-Reference-Format}
\bibliography{references}

\section{Mechanism and accounting details}\label{app:mechanism}
This appendix states the mechanisms of Section~\ref{sec:privacy} formally. Adjacency is the addition or
removal of one record throughout.

\paragraph{Rows and clipping.}
A record $(x, y)$ gives the row $z = [\phi(x); \psi(y)] \in \mathbb{R}^{d}$, where $\phi(x)$ has width
$m = 16$ and $\psi(y) \in \mathbb{R}^{K}$ is the label encoding. On the FLICS testbeds $\psi(y)$ is the
one-hot vector of the $K$ classes, standardised with the public class rate $1/K$; on E5c it is the
vector of the $K = L$ binary labels with entries $\pm 1$. In both cases $\|\psi(y)\|^2 = K$ for every
label. A row whose norm exceeds $C = \sqrt{\alpha^2 m + K}$ is scaled to norm $C$, with $\alpha = 2.25$.
The constant $C$ depends only on $m$, $K$ and $\alpha$, and none of them is estimated from the clients'
data.

\paragraph{Release.}
Let $z_1, \dots, z_n$ be the clipped rows of a client, and let $A = \sum_j z_j$ and
$B = \sum_j z_j z_j^{\top}$. The client releases
\[
  \tilde{A} = A + \sigma_A C\, \xi , \qquad
  \tilde{B} = B + \sigma_B C^2\, \frac{E + E^{\top}}{\sqrt{2}} ,
\]
where $\xi \in \mathbb{R}^{d}$ and $E \in \mathbb{R}^{d \times d}$ have independent standard normal
entries. The noise on $\tilde{B}$ is symmetric, like $B$ itself.

\begin{proposition}\label{prop:release}
The release $(\tilde{A}, \tilde{B})$ of a client satisfies $\mu$-Gaussian differential
privacy~\cite{dong2022gaussian} with
\[
  \mu^2 = \frac{1}{\sigma_A^2} + \frac{1}{2 \sigma_B^2} ,
\]
and therefore $(\varepsilon, \delta)$-differential privacy for every $\varepsilon \ge 0$
with~\cite{balle2018improving}
\[
  \delta = \Phi\!\left(\frac{\mu}{2} - \frac{\varepsilon}{\mu}\right)
         - e^{\varepsilon}\, \Phi\!\left(-\frac{\mu}{2} - \frac{\varepsilon}{\mu}\right) ,
\]
where $\Phi$ is the standard normal distribution function. The same holds for the joint release of the
fingerprints of all clients.
\end{proposition}

\begin{proof}
Adding or removing a record with clipped row $z$ changes $(A, B)$ by $\pm (z, z z^{\top})$. The release
adds independent Gaussian noise to the entries of $A$ and to the entries of $B$ on and above the
diagonal; the entries below the diagonal are copies. A Gaussian mechanism with independent noise of
variance $v_l$ on coordinate $l$ and a shift $\Delta$ between adjacent data sets is $\mu$-Gaussian
differentially private with $\mu^2 = \sum_l \Delta_l^2 / v_l$. For $\tilde{A}$ every coordinate has
variance $\sigma_A^2 C^2$, which contributes $\|z\|^2 / (\sigma_A^2 C^2)$. For $\tilde{B}$, writing
$s = \sigma_B C^2$, a diagonal entry has variance $2 s^2$ and an entry above the diagonal has variance
$s^2$, which contributes
\[
  \sum_{i} \frac{z_i^4}{2 s^2} + \sum_{i < j} \frac{z_i^2 z_j^2}{s^2}
  = \frac{\|z z^{\top}\|_F^2}{2 s^2} = \frac{\|z\|^4}{2 \sigma_B^2 C^4} .
\]
Since $\|z\| \le C$, the sum of the two contributions is at most $1/\sigma_A^2 + 1/(2\sigma_B^2)$, with
equality when $\|z\| = C$. The expression for $\delta$ is the exact privacy curve of a $\mu$-Gaussian
differentially private mechanism. A record belongs to one client, so it changes the release of that
client only, and the releases of the other clients are independent of it; the joint release therefore
has the same guarantee.
\end{proof}

\paragraph{Calibration.}
Given $\varepsilon_s$ and $\delta$, we take $\mu$ as the solution of the equation for $\delta$ in
Proposition~\ref{prop:release} at $\varepsilon = \varepsilon_s$, which is unique. The noise scales are
then set by $1/\sigma_A^2 = \rho\, \mu^2$ and $1/(2\sigma_B^2) = (1 - \rho)\, \mu^2$ with $\rho = 0.1$. A
fingerprint that consists of the first moment alone releases only $\tilde{A}$, with
$\sigma_A = 1/\mu$.

\paragraph{Post-processing.}
The first moment is computed from the release as $\tilde{A}/n$ and the second moment as
$\tilde{M} = \tilde{B}/n - \tilde{A}\tilde{A}^{\top}/n^2$, where $n$ is the public nominal number of
rows per client, which does not depend on the client's data. $\tilde{M}$ is then truncated to its $k$
leading components, with negative eigenvalues set to zero. None of these steps uses the data again, so
they do not change the guarantee. In our experiments every client of a testbed holds $n$ rows by
construction, up to rounding in the partition.

\paragraph{Training.}
Training runs $T$ steps of DP-SGD on the records that the model is trained on. In each step every record
is included independently with probability $q$. For an included record $(x, y)$ of client $i$ the
gradient of the loss of $f_\theta(x, \tilde{\mathbf{s}}_i)$ is computed and clipped to norm $c$. The
clipped gradients are summed, and Gaussian noise with covariance $\sigma_g^2 c^2 I$ is added to the sum;
a step in which no record is included consists of the noise alone. Such a step is a sampled Gaussian
mechanism. We write $\gamma_\alpha(q, \sigma_g)$ for its R\'enyi divergence of order $\alpha$, which we
compute numerically~\cite{mironov2019sampled}.

\begin{proposition}\label{prop:composition}
Let the fingerprints of all clients be released as in Proposition~\ref{prop:release} with parameter
$\mu$, and let the model then be trained for $T$ steps as above with the released fingerprints as
conditioning inputs. The released fingerprints together with all intermediate models satisfy
$(\varepsilon, \delta)$-differential privacy with
\[
  \varepsilon = \min_{\alpha > 1} \left[ \frac{\alpha \mu^2}{2} + T\, \gamma_\alpha(q, \sigma_g)
     + \log\frac{\alpha - 1}{\alpha} - \frac{\log \delta + \log \alpha}{\alpha - 1} \right] .
\]
\end{proposition}

\begin{proof}
The release of the fingerprints is a Gaussian mechanism whose ratio of sensitivity to noise is $\mu$, and
its R\'enyi divergence of order $\alpha$ is $\alpha \mu^2 / 2$~\cite{mironov2017renyi}. Now fix the
released fingerprints. They are constants during training, so a record enters a step only through its
own gradient, and adding or removing the record changes the sum of clipped gradients by at most $c$.
Every step is therefore a sampled Gaussian mechanism with divergence $\gamma_\alpha(q, \sigma_g)$,
whatever the values of the fingerprints and of the current model, and $T$ steps compose to
$T \gamma_\alpha(q, \sigma_g)$. By the adaptive composition of R\'enyi differential
privacy~\cite{mironov2017renyi}, the release followed by training on its output has divergence
$\alpha \mu^2 / 2 + T \gamma_\alpha(q, \sigma_g)$ at every order $\alpha$. The stated $\varepsilon$
follows from the conversion of R\'enyi differential privacy to
$(\varepsilon, \delta)$~\cite{canonne2020discrete}.
\end{proof}

The second step of the proof is where the noise on the fingerprint is needed. A fingerprint computed
without noise is a function of all records of the client, so adding or removing one record would change
the gradients of the client's other records as well, and the sum would change by more than $c$.

We take the minimum over a grid of orders $\alpha$ from 1.001 to 256. The gradient budget
$\varepsilon_g$ is the same expression without the term $\alpha \mu^2 / 2$. At $\delta = 10^{-5}$ the
budget $\varepsilon_s = 10$ corresponds to $\mu = 2.00$, that is $\sigma_A = 1.58$ and
$\sigma_B = 0.37$. For the entries of Table~\ref{tab:headline} at $\varepsilon_g \le 10$ with the released
fingerprint, the composed budget is between 15.6 and 15.9 on the four FLICS testbeds and 15.0 on E5c.
The composition through R\'enyi divergences is slightly lossy: for the release alone it gives 10.7
instead of the 10 of the exact curve, which is the smallest composed budget of CondFL with the released
statistic.

\paragraph{Reference methods.}
FedAvg trains one model on all records with DP-SGD, and its budget is the $\varepsilon_g$ of that run.
Oracle and Local train one model per cluster or per client, each with its own run of DP-SGD on the
records of that cluster or client, at a sampling rate relative to those records. Every record belongs to
one client and to one cluster, so it is used in exactly one of these runs, and adding or removing it
changes the input of that run only. By parallel composition, the collection of models is
$(\varepsilon, \delta)$-differentially private with $\varepsilon$ the largest $\varepsilon_g$ among the
runs, and this is the budget we report for Oracle and Local. The budgets of the individual runs differ
little.

\section{Testbeds, models and training}\label{app:testbeds}
\begin{table*}
  \centering
  \small
  \begin{tabular}{ll rr rr}
\toprule
 & & & & \multicolumn{2}{c}{Oracle $-$ FedAvg} \\
\cmidrule(lr){5-6}
family & what differs between clusters & testbeds & used & smallest & largest \\
\midrule
E1 & classes held & 25 & 10 & 0.003 & 0.227 \\
E2a & inputs: which sub-classes make up each class & 21 & 3 & 0.000 & 0.045 \\
E2b & inputs: image rotation & 8 & 0 & -0.001 & 0.013 \\
E3a & labelling by concept & 15 & 13 & 0.075 & 0.204 \\
E3b & labelling by permutation & 24 & 20 & 0.317 & 0.636 \\
E4a & dataset (two corpora) & 4 & 0 & 0.002 & 0.003 \\
E4b & labelling by concept and classes held & 3 & 3 & 0.205 & 0.224 \\
\midrule
all & & 100 & 49 & & \\
\bottomrule
\end{tabular}

  \caption{The families of the FLICS catalogue: the number of testbeds, the number used in the
  comparisons of statistics, and the smallest and largest difference in test accuracy between Oracle and
  FedAvg without DP. A testbed is used only if this difference is at least 0.02.}
  \label{tab:headroom}
\end{table*}

\paragraph{FLICS testbeds.}
The catalogue has 100 testbeds in seven families (Table~\ref{tab:headroom}). A testbed fixes the data
set, the number of clusters and the number of clients per cluster. The data sets are
MNIST~\cite{lecun2010mnist}, Fashion-MNIST~\cite{xiao2017fmnist}, CIFAR-10 and
CIFAR-100~\cite{krizhevsky2009cifar}. The comparisons of statistics use 49 testbeds, and twelve were
trained under DP-SGD: the four main testbeds and the eight of Appendix~\ref{app:further-flics}.

\paragraph{CelebA testbeds.}
The $l$-th label of a client is read from one attribute of the $l$-th of the following pairs of CelebA~\cite{liu2015celeba}
attributes: (Male, Smiling), (Mouth Slightly Open, Wearing Lipstick), (High Cheekbones, Heavy Makeup),
(Attractive, No Beard), (Black Hair, Young), (Big Nose, Bangs) and (Wavy Hair, Bushy Eyebrows). The pairs
are ordered by how well their attributes can be predicted from the image, so the labels added at a
larger $L$ are the harder ones. There are three constructions. In E5a a cluster chooses one attribute of
each pair, which gives $2^L$ clusters; for $L = 8$ an eighth pair, (Blond Hair, Arched Eyebrows), is
added. In E5b a cluster in addition negates each label or not, separately for each label, which gives
$4^L$ clusters. E5c is E5a with one further choice, to negate all labels or none, and has
$2 \cdot 2^L$ clusters. The images are cropped to the centre, resized to $128 \times 128$ pixels and
dealt to the clients uniformly at random.

\paragraph{Models.}
For the $28 \times 28$ grey-scale images the model has two convolutional layers with 32 and 64 channels,
each followed by a ReLU and $2 \times 2$ max pooling, a fully connected layer of width 128 and the output
layer. For the $32 \times 32$ colour images it has four convolutional layers with 32, 32, 64 and 64
channels, each followed by group normalisation and a ReLU, with max pooling after the second and the
fourth, a fully connected layer of width 256 and the output layer. For CelebA it is a residual network on
$128 \times 128$ images: a $3 \times 3$ convolution with 16 channels, four stages of two residual blocks
with 16, 32, 64 and 128 channels, the first block of each stage with stride 2, group normalisation
throughout, and global average pooling, followed by a fully connected layer of width 256 and an output
layer for the $L$ labels, trained with a binary cross-entropy loss. We use group normalisation and not batch normalisation, because batch statistics
depend on several records and are not compatible with the clipping of per-example gradients. The
fingerprint enters at the fully connected layer as described in Section~\ref{sec:method}. FedAvg, Oracle
and Local train the same model without the map from the fingerprint. On the five main testbeds this
model has 1.14 million parameters on E1, 0.42 million on E3a and E3b, 1.12 million on E4b and 0.74 million
on E5c. Conditioning adds 2.6\% on E1 (first moment), 5.8\% on E3a and 4.8\% on E4b (both moments, full
matrix), 0.8\% on E3b (second moment, low-rank map) and 1.0\% on E5c (both moments, low-rank map).

\paragraph{Public embedding.}
The embedding $\phi$ is a convolutional encoder with an output of width 16. For the testbeds on MNIST and
Fashion-MNIST it is trained on EMNIST letters~\cite{cohen2017emnist}, for those on CIFAR-10 on CIFAR-100,
and for the testbed on CIFAR-100 on CIFAR-10. For CelebA it is trained on FFHQ~\cite{karras2019ffhq} at $128 \times 128$ pixels to predict ten
attributes. In every case the data on which $\phi$ is trained are disjoint from the data of the testbed.

\paragraph{Training.}
All methods are trained with SGD with momentum 0.9, no weight decay and a constant learning rate, with
and without DP-SGD. Under DP-SGD the batches are drawn by Poisson sampling and the gradient of a record
is clipped to norm 1; without DP-SGD the batch size is 64 on the FLICS testbeds and 128 on CelebA. On
CelebA the images are flipped horizontally at random during training. Every configuration is run with
at least three seeds, and the selection is as described in Section~\ref{sec:setup}.

\section{Supplementary results on the main testbeds}

\subsection{Accuracy at fixed budgets}
\begin{table*}
  \centering
  \small
  \begin{tabular}{llrrrrrrrr}
\toprule
 & & \multicolumn{7}{c}{DP-SGD, gradient budget $\varepsilon_g \le$} & without \\
\cmidrule(lr){3-9}
testbed & method & 1 & 3 & 10 & 30 & 100 & 300 & 1000 & DP-SGD \\
\midrule
E1 & FedAvg & 0.127 & 0.218 & 0.320 & 0.392 & 0.426 & 0.447 & 0.447 & 0.452 \\
 & Local & 0.251 & 0.333 & 0.447 & 0.510 & 0.549 & 0.571 & 0.576 & 0.576 \\
 & Oracle & 0.418 & 0.505 & 0.582 & 0.629 & 0.657 & 0.665 & 0.665 & 0.679 \\
 & CondFL, $\varepsilon_s{=}\infty$ & 0.357 & 0.491 & 0.596 & 0.641 & 0.666 & 0.672 & 0.673 & 0.680 \\
 & CondFL, $\varepsilon_s{=}10$ & 0.346 & 0.487 & 0.593 & 0.641 & 0.664 & 0.671 & 0.677 & 0.682 \\
\addlinespace
E3a & FedAvg & 0.784 & 0.788 & 0.792 & 0.790 & 0.790 & 0.790 & 0.790 & 0.794 \\
 & Local & 0.627 & 0.726 & 0.803 & 0.851 & 0.879 & 0.895 & 0.898 & 0.918 \\
 & Oracle & 0.956 & 0.975 & 0.983 & 0.985 & 0.988 & 0.988 & 0.988 & 0.993 \\
 & CondFL, $\varepsilon_s{=}\infty$ & 0.958 & 0.976 & 0.984 & 0.987 & 0.989 & 0.989 & 0.990 & 0.993 \\
 & CondFL, $\varepsilon_s{=}10$ & 0.958 & 0.976 & 0.981 & 0.987 & 0.989 & 0.989 & 0.989 & 0.994 \\
\addlinespace
E3b & FedAvg & 0.482 & 0.496 & 0.495 & 0.504 & 0.504 & 0.504 & 0.504 & 0.515 \\
 & Local & 0.174 & 0.396 & 0.589 & 0.679 & 0.708 & 0.721 & 0.724 & 0.758 \\
 & Oracle & 0.811 & 0.854 & 0.875 & 0.883 & 0.894 & 0.899 & 0.899 & 0.908 \\
 & CondFL, $\varepsilon_s{=}\infty$ & 0.802 & 0.850 & 0.876 & 0.886 & 0.892 & 0.896 & 0.896 & 0.905 \\
 & CondFL, $\varepsilon_s{=}10$ & 0.771 & 0.845 & 0.871 & 0.883 & 0.887 & 0.892 & 0.893 & 0.912 \\
\addlinespace
E4b & FedAvg & 0.606 & 0.633 & 0.656 & 0.662 & 0.666 & 0.667 & 0.667 & 0.660 \\
 & Local & 0.558 & 0.677 & 0.739 & 0.772 & 0.795 & 0.809 & 0.820 & 0.822 \\
 & Oracle & 0.722 & 0.772 & 0.814 & 0.845 & 0.866 & 0.873 & 0.877 & 0.877 \\
 & CondFL, $\varepsilon_s{=}\infty$ & 0.680 & 0.760 & 0.813 & 0.845 & 0.862 & 0.864 & 0.864 & 0.880 \\
 & CondFL, $\varepsilon_s{=}10$ & 0.680 & 0.755 & 0.808 & 0.834 & 0.844 & 0.847 & 0.851 & 0.882 \\
\addlinespace
E5c & FedAvg & 0.499 & 0.500 & 0.500 & 0.500 & 0.500 & 0.500 & 0.500 & 0.498 \\
 & Local & 0.569 & 0.579 & 0.608 & 0.685 & 0.722 & 0.729 & 0.751 & 0.795 \\
 & Oracle & 0.573 & 0.700 & 0.795 & 0.835 & 0.855 & 0.864 & 0.865 & 0.867 \\
 & CondFL, $\varepsilon_s{=}\infty$ & 0.824 & 0.865 & 0.886 & 0.890 & 0.896 & 0.903 & 0.903 & 0.911 \\
 & CondFL, $\varepsilon_s{=}10$ & 0.817 & 0.868 & 0.886 & 0.890 & 0.895 & 0.901 & 0.901 & 0.911 \\
\bottomrule
\end{tabular}

  \caption{Test accuracy of every method at fixed gradient budgets $\varepsilon_g$ and
  without DP-SGD, on the five main testbeds. Each cell is the configuration and epoch with the
  best validation accuracy within the budget, at least three seeds, reported on test; CondFL on
  the held-out reading. Local is listed for comparison only.}
  \label{tab:operating-points}
\end{table*}

Table~\ref{tab:operating-points} gives the test accuracy of every method at seven gradient budgets and
without DP-SGD; Table~\ref{tab:headline} is its column at $\varepsilon_g \le 10$. Every entry is the
best among several configurations and epochs, chosen on validation accuracy, and is therefore slightly
optimistic. This holds for all methods alike. At the largest budget, $\varepsilon_g \le 1000$, the
methods have nearly reached their accuracy without DP-SGD. Oracle is within 0.014 of it on all five
testbeds. CondFL with the released statistic is within 0.01 on E1, E3a and E5c, and 0.02 and 0.03 below
it on E3b and E4b.

\begin{figure}
  \centering
  \includegraphics[width=\columnwidth]{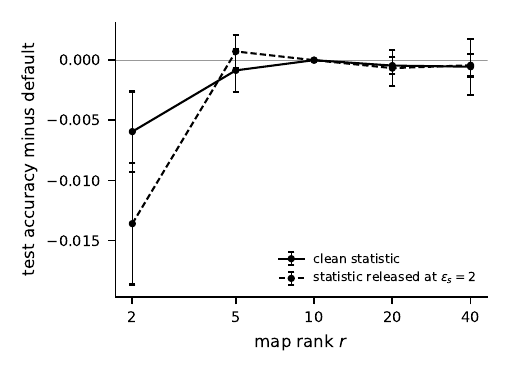}
  \caption{Rank $r$ of the low-rank map on E5c (CelebA, 32 clusters), against the default
  $r = 10$. Test accuracy on the held-out reading minus the
  accuracy at the default, with 95\% intervals of the paired per-seed differences (6 seeds).}
  \label{fig:ablation-map-rank}
\end{figure}

\subsection{Accuracy against the composed budget}\label{app:total-budget}
\begin{figure*}
  \centering
  \includegraphics[width=\textwidth]{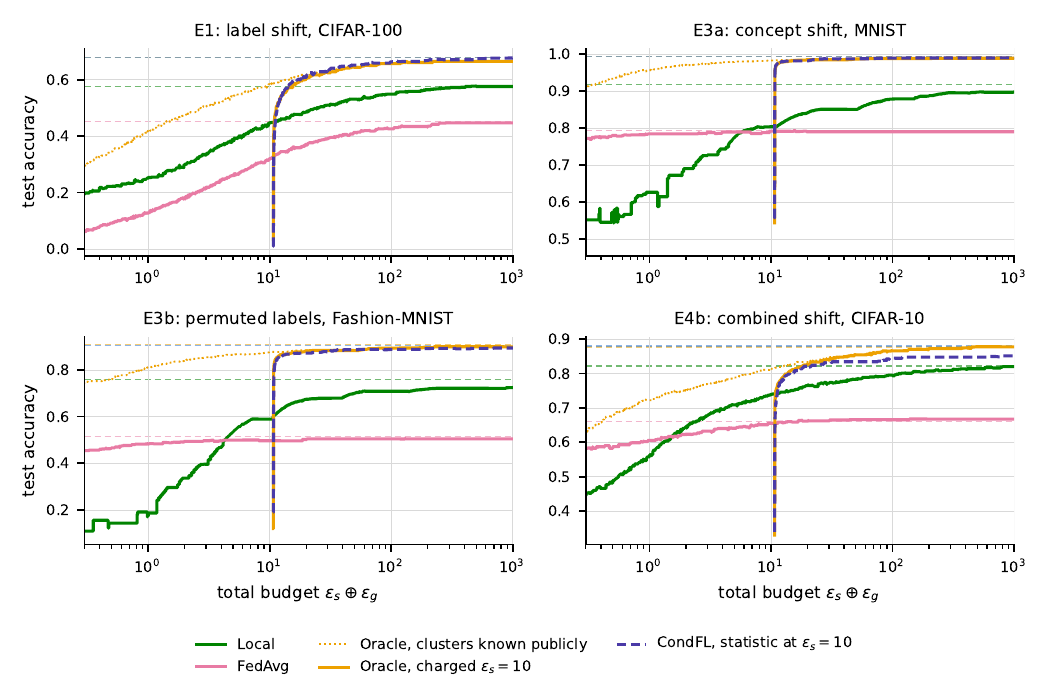}
  \caption{As Figure~\ref{fig:dpsgd-flics}, against the total budget: the gradient budget for FedAvg
  and Local, and the composed budget $\varepsilon_s \oplus \varepsilon_g$ for CondFL with the
  statistic released at $\varepsilon_s = 10$. Oracle is drawn charged the same $\varepsilon_s$ (solid)
  and at its gradient budget alone, as if the clusters were known publicly (dotted).}
  \label{fig:dpsgd-flics-total}
\end{figure*}

\begin{figure}
  \centering
  \includegraphics[width=\columnwidth]{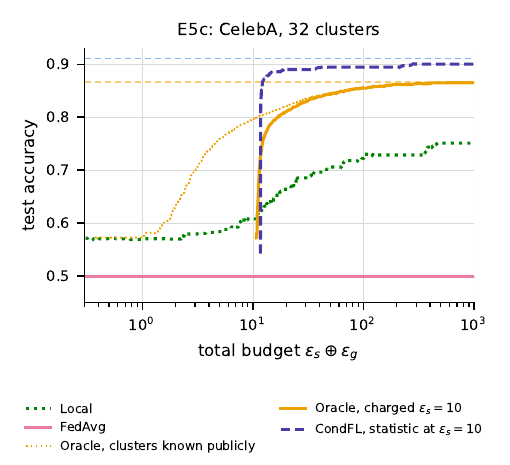}
  \caption{As Figure~\ref{fig:dpsgd-flics-total}, on the CelebA testbed with 32 clusters.}
  \label{fig:dpsgd-e5c-total}
\end{figure}

Figures~\ref{fig:dpsgd-flics-total} and~\ref{fig:dpsgd-e5c-total} show the results of
Section~\ref{sec:dpsgd} against the total budget. For FedAvg and Local this is the gradient budget. For
CondFL with the statistic released at $\varepsilon_s = 10$ it is the composed budget
$\varepsilon_s \oplus \varepsilon_g$, which is at least 10.7; CondFL with the clean statistic has no
finite total budget and is not shown. Oracle is drawn twice: charged the budget of the fingerprints, as
in the main text (solid), and at its gradient budget alone, which is the case in which the clusters are
known publicly (dotted). With Oracle charged, CondFL is within 0.01 of it on the four FLICS testbeds at
total budgets of at most 12, 16 and 30, and 0.021 below on E4b at a total of 100. On E5c it is ahead by
0.11 at a total of 12, 0.09 at 16, 0.06 at 30 and 0.04 at 100.

\subsection{Cost of the release per testbed}

\begin{figure}
  \centering
  \includegraphics[width=\columnwidth]{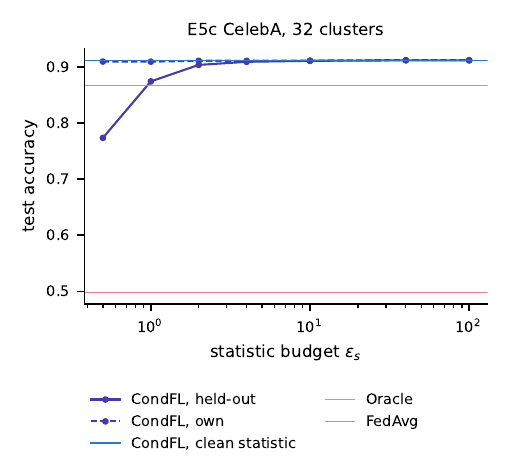}
  \caption{As Figure~\ref{fig:release-cost-per-testbed}, on the CelebA testbed with 32 clusters.}
  \label{fig:release-cost-e5c}
\end{figure}

\begin{figure*}
  \centering
  \includegraphics[width=\textwidth]{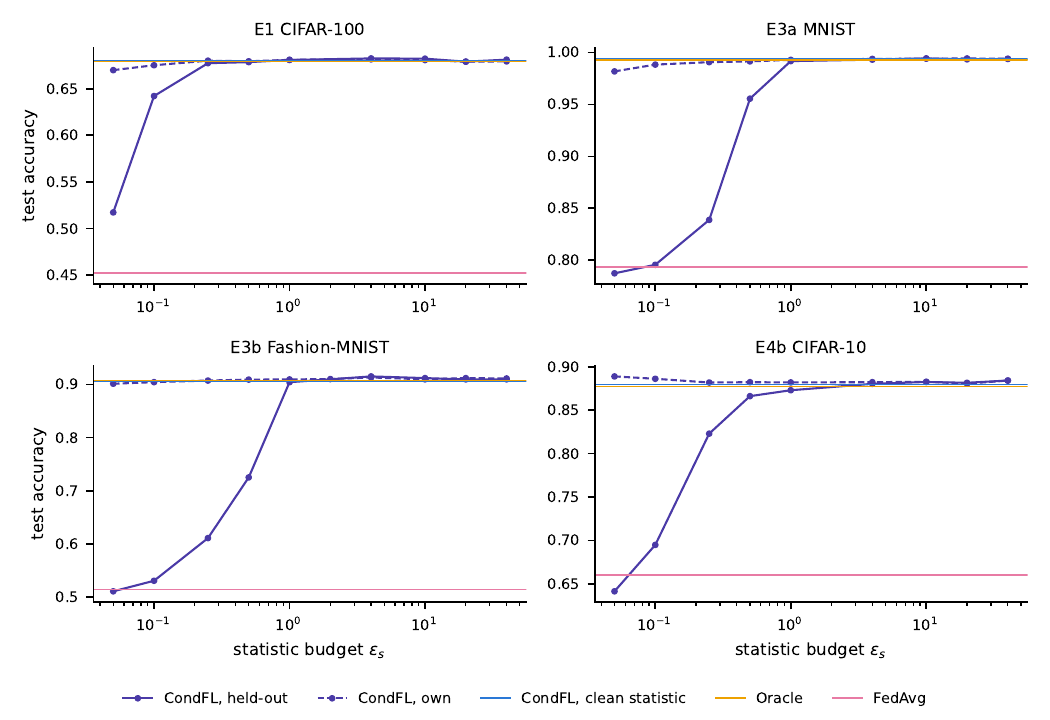}
  \caption{Cost of releasing the statistic on the four FLICS main testbeds, in accuracy: CondFL trained
  without DP-SGD on a statistic released at $\varepsilon_s$, read on a held-out realisation of the
  released statistic and on the client's own.}
  \label{fig:release-cost-per-testbed}
\end{figure*}

Figures~\ref{fig:release-cost-per-testbed} and~\ref{fig:release-cost-e5c} show, for each of the five main
testbeds, the test accuracy of
CondFL trained without DP-SGD on a statistic released at $\varepsilon_s$, on the held-out and on the own
reading. It is the experiment of Section~\ref{sec:release-cost} with the testbeds shown separately and in
accuracy instead of the share of the gap between FedAvg and Oracle. On every testbed the own reading stays
level, within 0.012 of the accuracy with the clean statistic at every $\varepsilon_s$, while the held-out
reading falls at small $\varepsilon_s$. The held-out reading is within 0.01 of the accuracy with the clean
statistic from $\varepsilon_s = 0.25$ on E1, from 1 on E3a, E3b and E4b, and from 2 on E5c. At the smallest
$\varepsilon_s$ it is at or near the accuracy of FedAvg on E3a, E3b and E4b (0.787, 0.511 and 0.641 against
0.794, 0.515 and 0.660).

\subsection{Ablations}\label{app:ablations}

\begin{figure*}
  \centering
  \includegraphics[width=\textwidth]{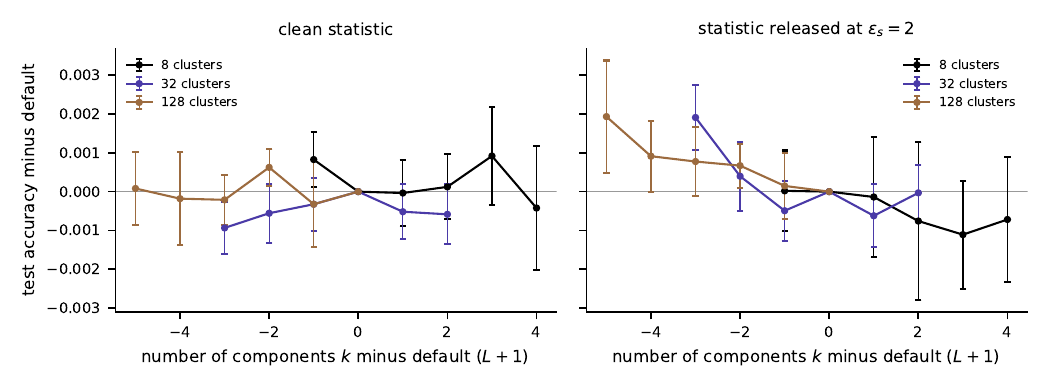}
  \caption{Number of components $k$ of the second moment on E5c (CelebA) with 8, 32 and 128
  clusters, against the default $k = L+1$ for $2\cdot 2^{L}$ clusters. Test accuracy on the
  held-out reading minus the accuracy at the default, with 95\% intervals of the paired per-seed
  differences (12 seeds).}
  \label{fig:ablation-factor-rank}
\end{figure*}

\begin{figure*}
  \centering
  \includegraphics[width=\textwidth]{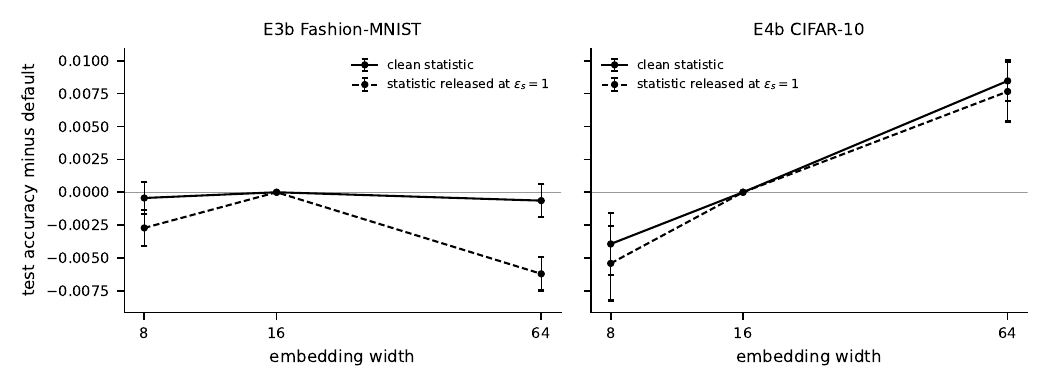}
  \caption{Width of the public embedding against the default 16, on the two testbeds
  where it was varied. Own reading (these runs have no held-out reading), paired differences as
  in Figure~\ref{fig:ablation-factor-rank} (16 seeds).}
  \label{fig:ablation-embedding-width}
\end{figure*}

We varied three settings of the fingerprint and of the map, one at a time, for models trained without
DP-SGD, with the clean statistic and with a released one ($\varepsilon_s = 2$ on E5c and
$\varepsilon_s = 1$ on the FLICS testbeds). The figures show the difference in test accuracy to the
default, with 95\% intervals. The number of components $k$ of the second moment makes no difference
(Figure~\ref{fig:ablation-factor-rank}): on E5c with 8, 32 and 128 clusters no value from 2 to 7 differs
from the default by more than 0.002. The rank $r$ of the low-rank map matters only when it is very small
(Figure~\ref{fig:ablation-map-rank}): $r = 2$ is worse than the default $r = 10$ by 0.006 with the clean
statistic and by 0.014 with the released one, and $r = 5$, 20 and 40 are within 0.001 of it. The width
of the public embedding has an effect that depends on the testbed
(Figure~\ref{fig:ablation-embedding-width}). On E4b a width of 64 is better than the default 16 by 0.008,
with the clean and with the released statistic; on E3b with the released statistic it is worse by 0.006.
A width of 8 is never better than 16.

\subsection{Membership-inference audit}\label{app:mia}
\emph{Design.} For each of the four FLICS main testbeds we train two fleets of 65 models under DP-SGD,
one with the clean statistic and one with the statistic released at $\varepsilon_s = 10$. The two fleets
are identical in everything else: the records each model is trained on, the initialisation and the
sampling of the batches. Every record is in the training set of about 69\% of the models, and each model
is attacked in turn with the other 64 as shadow models. The configuration is, for each testbed, the one
that Figure~\ref{fig:dpsgd-flics} selects at $\varepsilon_g \le 10$ with the released statistic, attacked
at its last epoch within that budget ($\varepsilon_g = 9.98$).

We ran eight attacks, among them LiRA~\cite{carlini2022membership} and
BaVarIA~\cite{brannvall2026bavaria}, and report $\tau = \log(\mathrm{TPR}/\mathrm{FPR})$ at a
false-positive rate of 1\% for the one whose estimate has the least noise. This is the BASE attack of
Lassila et al.~\cite{lassila2025base}, which centres the score of a record under the target model on its
scores under all shadow models and is closely related to RMIA~\cite{zarifzadeh2024lowcost}. We refer to
it as BASE1, its name in the hierarchy of attacks of~\cite{brannvall2026bavaria}. In this appendix
leakage is given as $\tau$, the logarithm of the ratio that the main text gives as a true-positive rate:
$\tau = 0$ is a true-positive rate equal to the false-positive rate.

\emph{Test.} The question is whether releasing the statistic with noise lowers the measured leakage. The
quantity tested is the difference between $\tau$ with the released statistic and $\tau$ with the clean
statistic, averaged over the four testbeds. Its uncertainty is estimated with a paired bootstrap over
target models, in which the same resampled models are used in both fleets. Before the two fleets were
compared we fixed the configuration, the attack, the false-positive rate, and a margin of 0.1 in $\tau$.
The margin is the smallest difference that we regard as relevant; it corresponds to a change of about
10\% in the true-positive rate at a given false-positive rate. The leakage is taken to be the same with
and without the release if the difference lies within the margin with 95\% confidence.

\emph{Result.} Table~\ref{tab:mia} shows the result. The difference between the released and the clean
statistic is at most 0.005 on each testbed, and $-0.003$ averaged over the four, with a 95\% interval
from $-0.013$ to $+0.007$, which is well inside the margin. The same holds for the configurations
selected at budgets from $\varepsilon_g \le 3$ to $\varepsilon_g \le 30$ (difference $+0.001$, interval
$-0.004$ to $+0.005$) and at a false-positive rate of 0.1\% ($-0.028$, interval $-0.062$ to $+0.007$).

\emph{Own and peer query.} With the clean statistic, an attack that queries the model with the client's
own statistic reaches a $\tau$ that is 0.005 higher than one that queries it with a statistic computed
from other clients of the cluster, which does not contain the target record (``peer'' in the table). The
interval of this difference, 0.001 to 0.010, excludes zero, so the statistic does give the attacker
something, but the amount is small: about half a percent of the true-positive rate. At a false-positive
rate of 0.1\% the difference is not distinguishable from zero (0.006, interval $-0.008$ to $+0.022$). E5c
was not audited.

\begin{table*}
  \centering
  \small
  \begin{tabular}{l rrr ll}
\toprule
 & \multicolumn{3}{c}{$\tau$, statistic} & \multicolumn{2}{c}{difference [95\% interval]} \\
\cmidrule(lr){2-4}\cmidrule(lr){5-6}
testbed & clean & released & peer & released $-$ clean & clean $-$ peer \\
\midrule
E1 CIFAR-100 & 0.413 & 0.410 & 0.411 & $-0.003$ [$-0.016$, $+0.011$] & $+0.002$ [$-0.003$, $+0.007$] \\
E3a MNIST & 0.194 & 0.196 & 0.190 & $+0.002$ [$-0.014$, $+0.016$] & $+0.004$ [$-0.003$, $+0.014$] \\
E3b Fashion-MNIST & 0.299 & 0.294 & 0.290 & $-0.005$ [$-0.025$, $+0.014$] & $+0.009$ [$+0.000$, $+0.017$] \\
E4b CIFAR-10 & 0.205 & 0.200 & 0.199 & $-0.005$ [$-0.032$, $+0.023$] & $+0.006$ [$-0.004$, $+0.017$] \\
\midrule
pooled & & & & $-0.003$ [$-0.013$, $+0.007$] & $+0.005$ [$+0.001$, $+0.010$] \\
\bottomrule
\end{tabular}

  \caption{Membership inference against CondFL trained under DP-SGD at $\varepsilon_g = 10$,
  with the statistic clean or released at $\varepsilon_s = 10$. $\tau = \log(\mathrm{TPR}/\mathrm{FPR})$
  at a false-positive rate of 1\%, so $\tau = 0$ is an attack that learns nothing; ``peer'' queries
  the model with a statistic that does not contain the target's data. 65 models per fleet, each the
  target in turn; intervals from a paired bootstrap over target models.}
  \label{tab:mia}
\end{table*}

\begin{figure*}
  \centering
  \includegraphics[width=\textwidth]{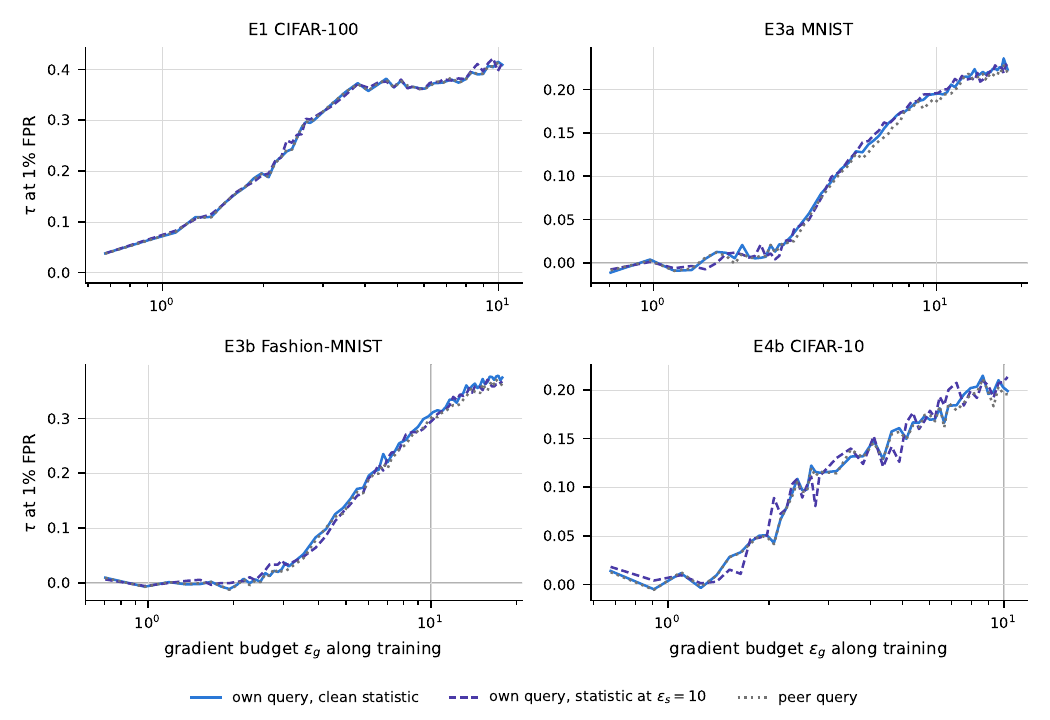}
  \caption{Membership inference along training under DP-SGD, for the configuration of
  Table~\ref{tab:mia} on each testbed: $\tau$ at 1\% FPR against the gradient budget spent so
  far, for the own query with the clean statistic and with the statistic released at
  $\varepsilon_s = 10$, and for the peer query. The vertical line marks $\varepsilon_g = 10$.}
  \label{fig:mia-along-training}
\end{figure*}

\begin{figure*}
  \centering
  \includegraphics[width=\textwidth]{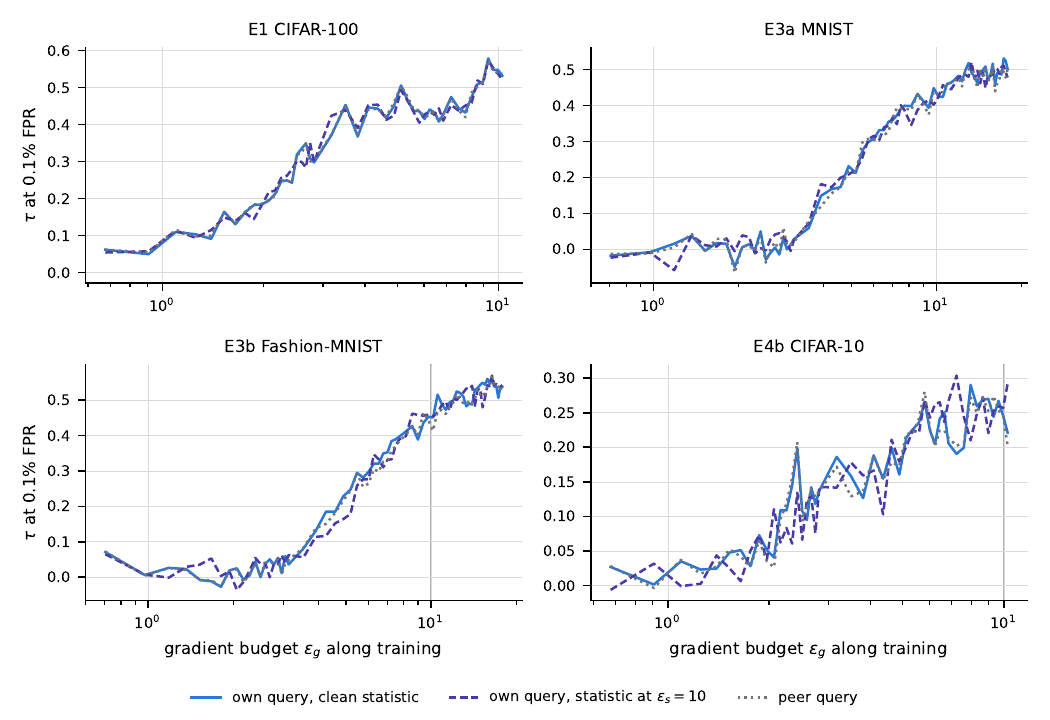}
  \caption{As Figure~\ref{fig:mia-along-training}, at a false-positive rate
  of 0.1\%.}
  \label{fig:mia-along-training-low-fpr}
\end{figure*}

\emph{Along training.} Figure~\ref{fig:mia-along-training} follows the attack along the training of the
configurations of Table~\ref{tab:mia}. On every testbed the curves for the clean statistic, for the
released statistic and for the peer query coincide. On E3a, E3b and E4b, $\tau$ stays near zero up to a
gradient budget of about 2 and then rises with the budget, to between 0.19 and 0.30 at
$\varepsilon_g = 10$. The measured leakage follows the gradient budget and not the statistic.
Figure~\ref{fig:mia-along-training-low-fpr} shows the same at a false-positive rate of 0.1\%, where the
estimates are noisier.

\begin{figure*}
  \centering
  \includegraphics[width=\textwidth]{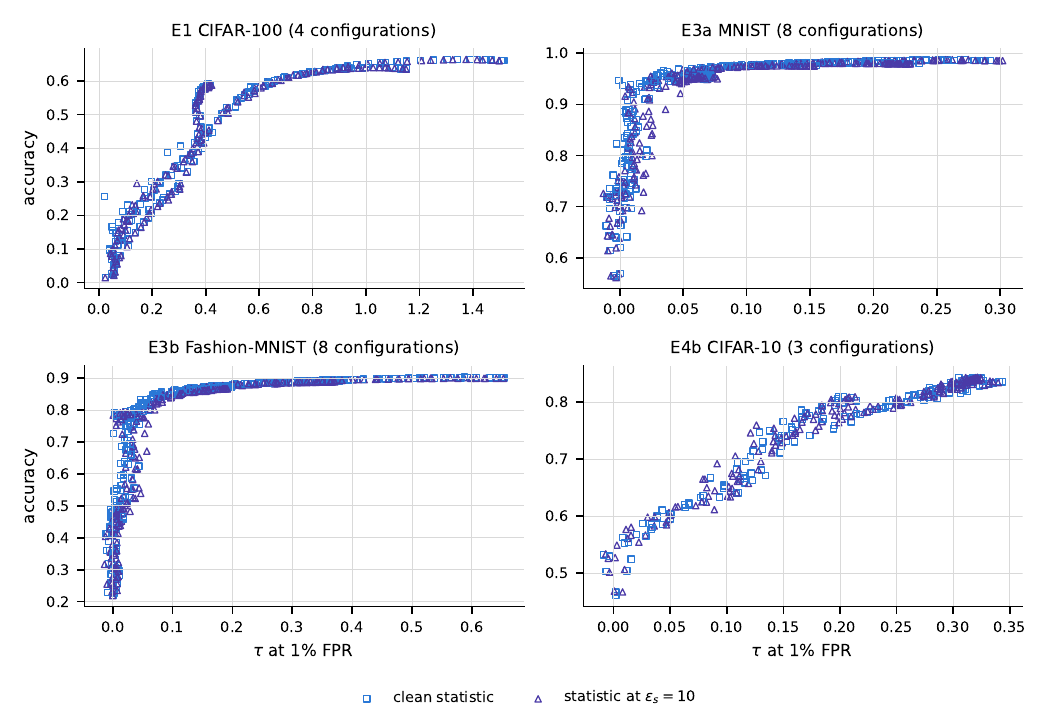}
  \caption{Accuracy against measured leakage under DP-SGD: every audited configuration at
  every attacked epoch ($\varepsilon_g \ge 1$), with the clean statistic (squares) and the
  statistic released at $\varepsilon_s = 10$ (triangles). $\tau$ at 1\% FPR; accuracy on rows that
  are not members.}
  \label{fig:mia-accuracy-tau}
\end{figure*}

\emph{Accuracy and leakage.} We attacked 8 configurations on E3a and on E3b, 3 on E4b and 4 on E1, each
with the clean and with the released statistic, in fleets of 65 models.
Figure~\ref{fig:mia-accuracy-tau} shows their accuracy against $\tau$ at every attacked epoch. For
every configuration the points with the clean and with the released statistic coincide. The figure also
shows that the measured leakage depends on how a model was trained and not only on its accuracy. On E1
the configuration of Table~\ref{tab:mia} reaches an accuracy of 0.59 at $\tau \approx 0.41$ and a budget
of about 10, whereas the other three configurations reach the same accuracy at $\tau \approx 0.63$ and
budgets between 17.6 and 47.4; in the figure it appears as a vertical string of points. A few isolated
points at low $\tau$ on E1 are single early epochs of a configuration with a large learning rate, at
which the models are unstable; they appear with the own and with the peer query alike.

\emph{Choice of the attack.} We report BASE1 at a false-positive rate of 1\% because the estimates of
$\tau$ are noisier for the other attacks and at 0.1\%, and because the largest of eight noisy estimates
is biased upward. The choice does not affect the comparison: for each of the eight attacks the
difference between the released and the clean statistic, averaged over the testbeds, lies within the
margin, and with the strongest of the eight attacks at every point the results with the clean and with
the released statistic coincide as well. We ran no attack on the fingerprint itself, which in DP-CondFL
does not leave the client; the comparison of the own with the peer query above is our measure of what
passes through it.

\begin{figure*}
  \centering
  \includegraphics[width=\textwidth]{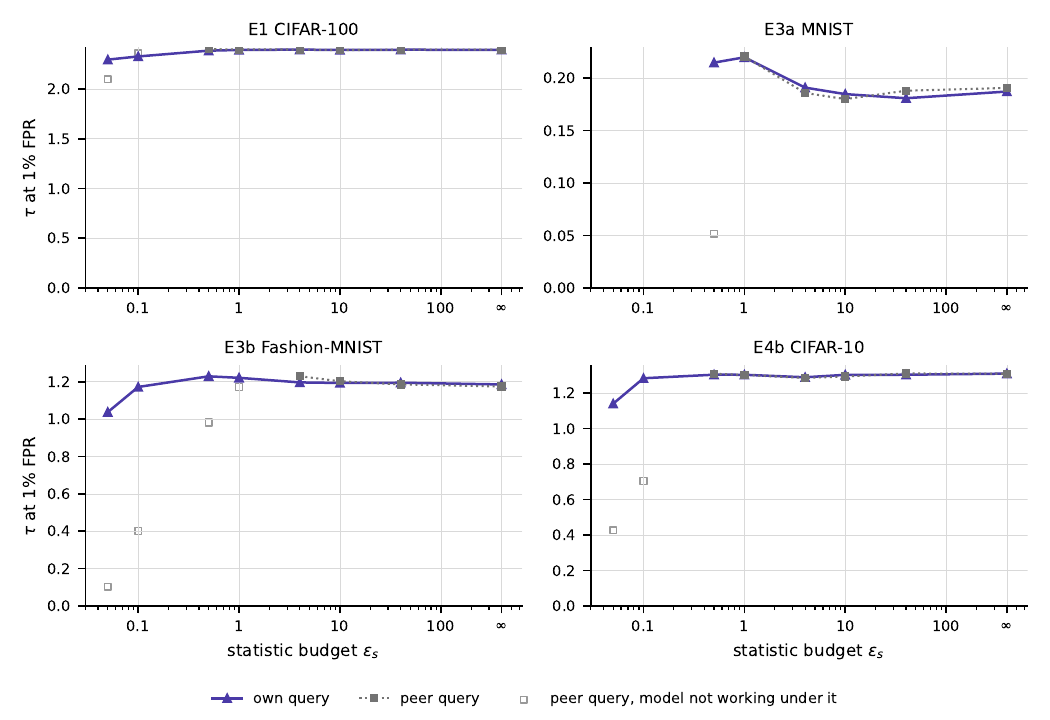}
  \caption{Membership inference without DP-SGD against the budget
  $\varepsilon_s$ of the released statistic, at one training configuration per testbed (the one
  selected at $\varepsilon_s = 10$); $\varepsilon_s = \infty$ is the clean statistic. $\tau$ at
  1\% FPR for the own query (the client's released statistic) and the peer query (a clean
  statistic of other clients of the cluster). Hollow squares: the model does not work under the
  peer statistic (accuracy more than 0.02 below the own query), so the peer query is not a
  control there. 65 models per fleet.}
  \label{fig:mia-without-dpsgd}
\end{figure*}

\begin{figure*}
  \centering
  \includegraphics[width=\textwidth]{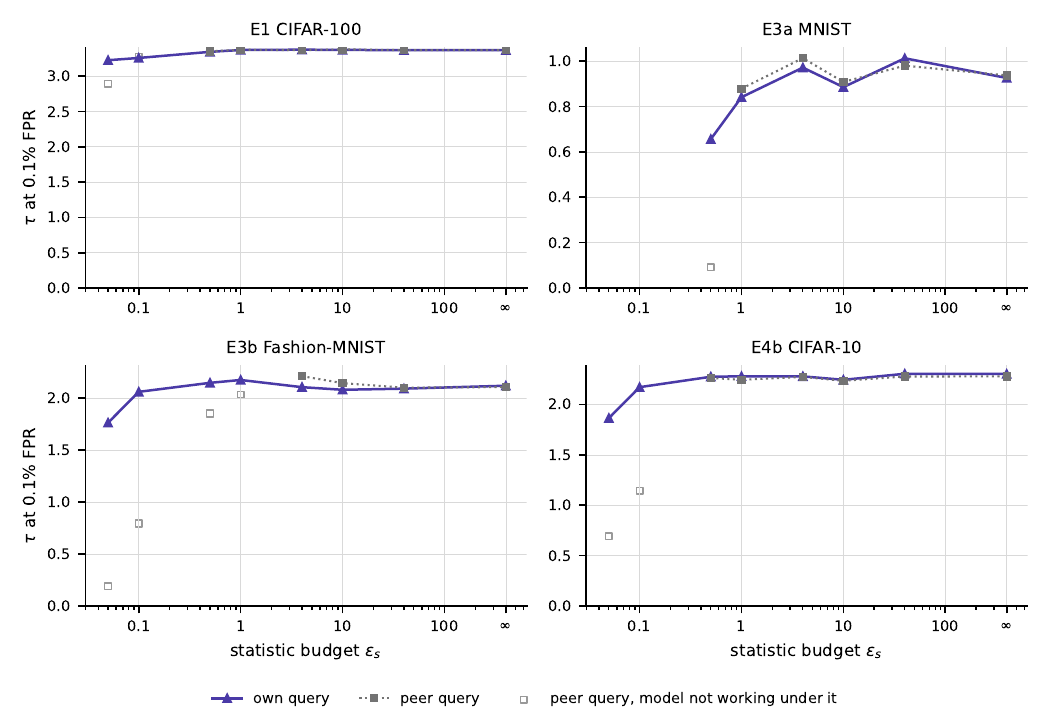}
  \caption{As Figure~\ref{fig:mia-without-dpsgd}, at a false-positive rate of 0.1\%.}
  \label{fig:mia-without-dpsgd-fpr0001}
\end{figure*}

\emph{Without DP-SGD.} Figures~\ref{fig:mia-without-dpsgd} and~\ref{fig:mia-without-dpsgd-fpr0001} show
the attack on models trained without DP-SGD, against the budget $\varepsilon_s$ of the released
statistic, at one training configuration per testbed. The attack is much stronger than under DP-SGD on
three of the four testbeds: with the clean statistic $\tau$ is 2.39 on E1, 1.19 on E3b and 1.31 on E4b,
against 0.41, 0.30 and 0.21 under DP-SGD at $\varepsilon_g = 10$. On E3a it is 0.19 in both cases. With
the client's own released statistic as the query, $\tau$ does not change with $\varepsilon_s$ from 0.5
upward (E1 2.39 to 2.40, E3a 0.18 to 0.22, E3b 1.19 to 1.23, E4b 1.29 to 1.31), and it is slightly lower
at $\varepsilon_s = 0.05$ (E1 2.30, E3b 1.04, E4b 1.14).

\begin{figure*}
  \centering
  \includegraphics[width=\textwidth]{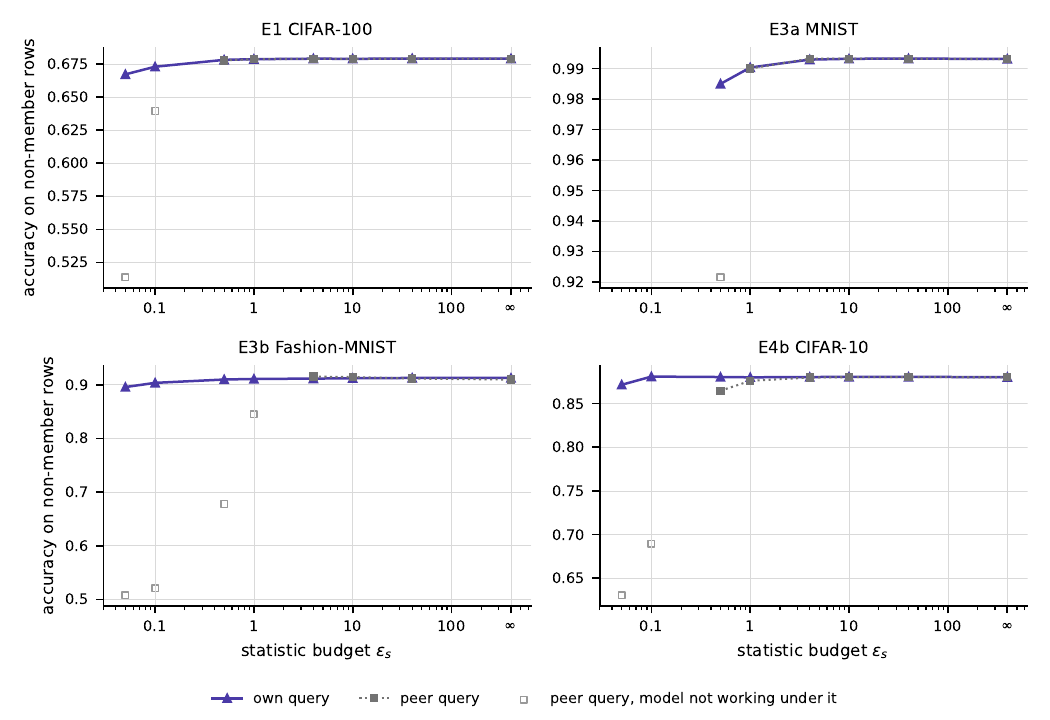}
  \caption{Accuracy of the models of Figure~\ref{fig:mia-without-dpsgd} on rows they were not
  trained on, when queried with the client's own released statistic and with the peer statistic. Where
  the two differ by more than 0.02 (hollow squares) the model does not work under a statistic other
  than the one it was trained with.}
  \label{fig:mia-without-dpsgd-accuracy}
\end{figure*}

The peer query gives the same $\tau$ as the own query from $\varepsilon_s = 0.5$ on E1 and E4b, from 1 on
E3a and from 4 on E3b. At smaller $\varepsilon_s$ the model has learned the noise draw of each client as
an identifier and does not work with another statistic
(Figure~\ref{fig:mia-without-dpsgd-accuracy}); at $\varepsilon_s = 0.05$ its accuracy with the peer
statistic is 0.51 on E1 and E3b and 0.63 on E4b. The lower $\tau$ of the peer query there reflects a
model that does not work, and these points are drawn hollow. On E3a there are no fleets below
$\varepsilon_s = 0.5$, because training at this configuration diverges there; at $\varepsilon_s = 0.5$ ten
of the 65 models diverged and are excluded, and between one and five at the other budgets.

\section{Further FLICS testbeds}\label{app:further-flics}

\begin{figure*}
  \centering
  \includegraphics[width=\textwidth]{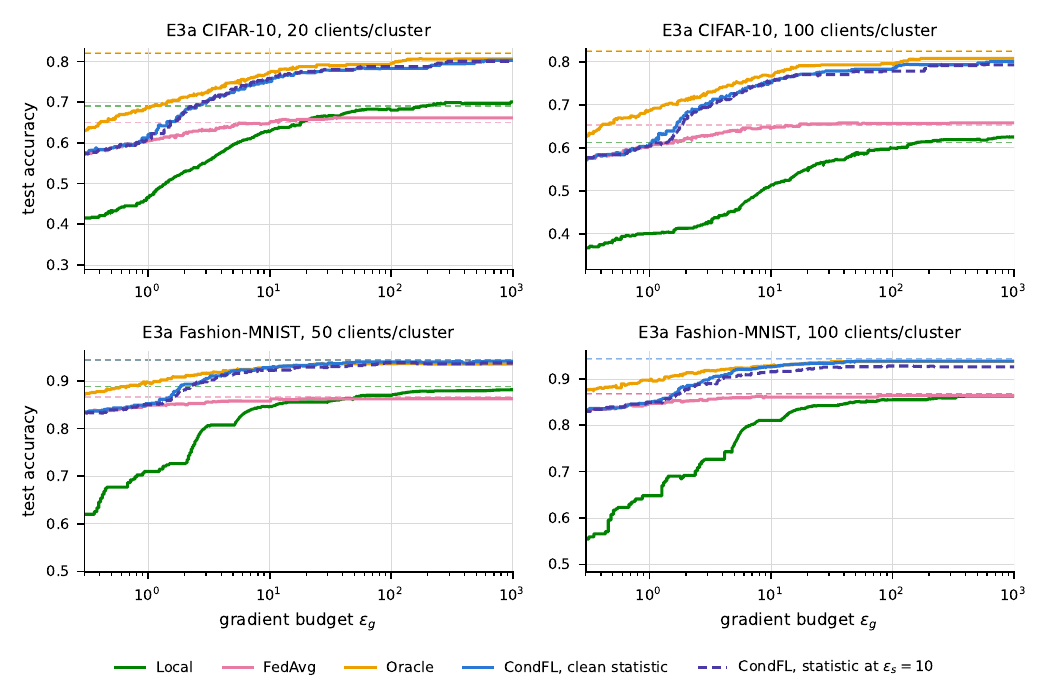}
  \caption{As Figure~\ref{fig:dpsgd-flics}, on four further testbeds with concept shift
  (E3a): CIFAR-10 and Fashion-MNIST at different numbers of clients per cluster.}
  \label{fig:dpsgd-flics-appendix-e3a}
\end{figure*}

\begin{figure*}
  \centering
  \includegraphics[width=\textwidth]{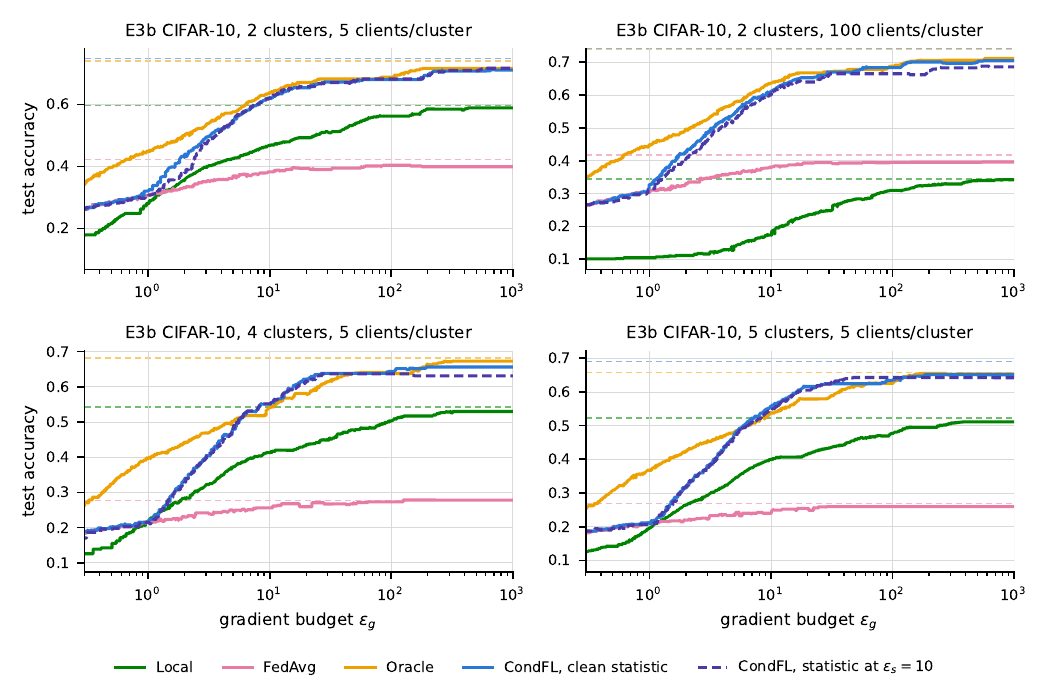}
  \caption{As Figure~\ref{fig:dpsgd-flics}, on four further testbeds with permuted labels
  (E3b): CIFAR-10 with 2, 4 and 5 clusters.}
  \label{fig:dpsgd-flics-appendix-e3b}
\end{figure*}

Figures~\ref{fig:dpsgd-flics-appendix-e3a} and~\ref{fig:dpsgd-flics-appendix-e3b} show the eight other
FLICS testbeds that were trained under DP-SGD, four with concept shift (E3a) and four with permuted
labels (E3b). They show the pattern of the four main testbeds; the numbers below are for CondFL with the
statistic released at $\varepsilon_s = 10$. At $\varepsilon_g \le 1$ CondFL is at the accuracy of FedAvg
on all eight testbeds, and Oracle is ahead, by 0.05 to 0.08 on the four with concept shift and by 0.13 to
0.18 on the four with permuted labels. At $\varepsilon_g \le 3$ and above CondFL is more accurate than
FedAvg and than Local on all eight. At $\varepsilon_g \le 10$ it is within 0.02 of Oracle on seven of them;
on E3b with 4 and with 5 clusters it is above Oracle, by 0.011 and 0.005, and on E3b with 2 clusters and
100 clients per cluster it is 0.036 below. At $\varepsilon_g \le 30$ it is within about 0.02 of Oracle on
all eight, and above it by 0.022 and 0.039 on E3b with 4 and 5 clusters. At the largest budgets the
accuracy with the released statistic is lower than with the clean statistic on three of the testbeds, by
0.01 to 0.03.

\section{The other CelebA constructions}\label{app:e5ab}

\begin{figure*}
  \centering
  \includegraphics[width=\textwidth]{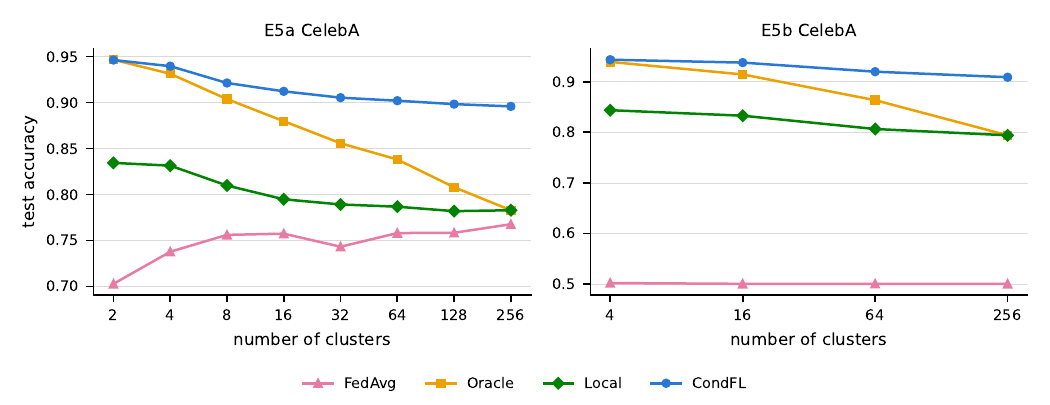}
  \caption{As Figure~\ref{fig:clusters}, on the two other CelebA constructions. In E5a each
  of the $L$ binary labels reads one of two attributes ($2^{L}$ clusters) and FedAvg is not at
  chance; in E5b each label additionally has a negation bit ($4^{L}$ clusters). Oracle with 256
  clusters is from a single seed on both.}
  \label{fig:clusters-e5ab}
\end{figure*}

Figure~\ref{fig:clusters-e5ab} repeats the experiment of Section~\ref{sec:many-clusters} on the two other
constructions, without DP. The pattern is that of E5c. On E5a the difference between CondFL and Oracle
grows from 0.000 with 2 clusters to 0.032 with 16 and 0.113 with 256, and on E5b from 0.004 with 4
clusters to 0.023 with 16 and 0.115 with 256. On E5a no label is negated, and FedAvg is between 0.70 and
0.77 and not at chance; the lead of CondFL over Oracle thus does not depend on a testbed in which FedAvg
fails completely.

\begin{figure*}
  \centering
  \includegraphics[width=\textwidth]{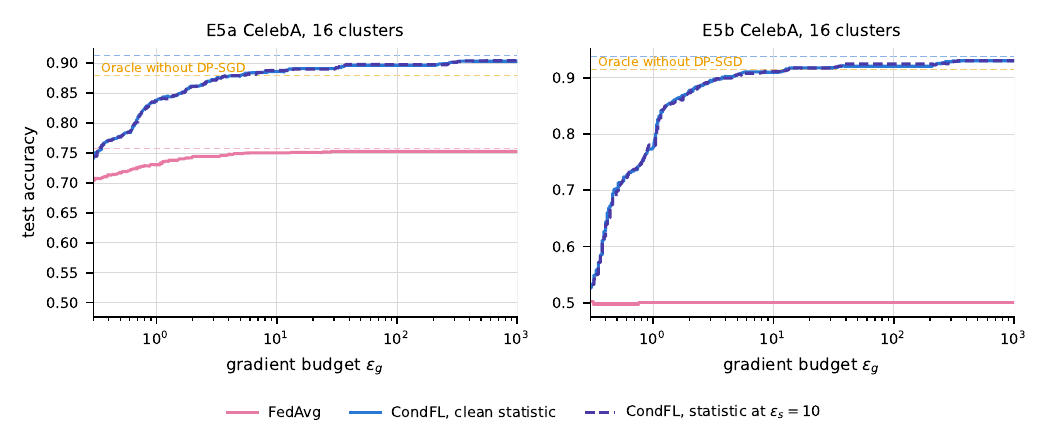}
  \caption{Test accuracy against the gradient budget under DP-SGD on E5a and E5b with 16
  clusters, for CondFL and FedAvg; Oracle and Local were not trained under DP-SGD on these
  testbeds. Thin dashed lines: levels without DP-SGD, including Oracle's.}
  \label{fig:dpsgd-e5ab}
\end{figure*}

Figure~\ref{fig:dpsgd-e5ab} shows CondFL and FedAvg under DP-SGD on E5a and E5b with 16 clusters; Oracle
and Local were not trained under DP-SGD on these testbeds. The accuracy of CondFL at
$\varepsilon_g \le 1$, 3 and 10 is 0.838, 0.872 and 0.886 on E5a, and 0.775, 0.894 and 0.910 on E5b. It
passes the accuracy that Oracle reaches without DP-SGD (0.880 on E5a, 0.915 on E5b) at a budget between 3
and 10 on E5a and between 10 and 30 on E5b. With the released statistic the accuracy is within 0.006 of
that with the clean statistic at all of these budgets. FedAvg is between 0.73 and 0.75 on E5a at these
budgets, and at chance on E5b.

\clearpage

\clearpage

\clearpage
\end{document}